\documentclass[sigconf,nonacm]{acmart}

\usepackage{booktabs}
\usepackage{multirow}
\usepackage{tabularx}
\usepackage{colortbl}
\usepackage{graphicx}
\usepackage{amsmath}
\usepackage{xcolor}
\usepackage{subcaption}
\usepackage{enumitem}
\usepackage{algorithm}
\usepackage{algpseudocode}
\setcopyright{none}

\begin{document}

\title[TopoBound]{TopoBound: From Pixel Proximity to Path Topology for Vision-Language Reasoning on Dense Maps}

\author{Yixuan Wang \qquad Pengyang Wang}
\authornote{Corresponding author.}
\affiliation{%
  \institution{State Key Laboratory of Internet of Things for Smart City and Department of Computer Science,\\University of Macau (UM) Advanced Research Institute in Hengqin Guangdong-Macao In-Depth Cooperation Zone,\\University of Macau, Macao SAR}
  \country{}
}
\email{yc67882@um.edu.mo, pywang@um.edu.mo}

\renewcommand{\shortauthors}{Yixuan Wang and Pengyang Wang}

\begin{abstract}
Parsing network connectivity and planning valid routes from dense 2D urban maps inherently suffers from a misalignment between 2D pixel proximity and 1D path topology. Although recent vision-language models (VLMs) incorporate local zooming, external tools, or reinforcement learning (RL) post-training, they remain constrained by two bottlenecks: vision encoders aggregate features by pixel proximity rather than true connectivity, while outcome-based post-training assigns uniform feedback such that a single step error invalidates the entire route, depriving rollouts of effective gradients and penalizing already correct connectivity judgments. To bridge this gap, we propose a \underline{Topo}logy-\underline{Bound\vphantom{p}}ed framework (\textbf{TopoBound}). For perception, it leverages intrinsic cross-modal attention to focus on local regions and applies topological soft masking (\textbf{TopoMask}) before encoding to attenuate disconnected structures, reconstructing dense views into sparse visual subgraphs that highlight connected paths. Over these subgraphs, TopoBound stabilizes cold-start exploration via process supervised fine-tuning and employs topology-aware RL (\textbf{Topo-GRPO}) to route deterministic graph verification signals to their corresponding decision spans, enabling partially erroneous trajectories to yield independent policy updates. Experiments across public benchmarks show that TopoBound improves route planning accuracy by up to 35.9 percentage points, surpassing open-source and mainstream closed-source models with strong zero-shot generalization to cross-domain industrial piping diagrams. Our code will be publicly available soon.

\end{abstract}


\maketitle
\raggedbottom
\fancyhead[RO,LE]{\small Preprint}

\section{Introduction}
\label{sec:intro}

Urban spatial topology reasoning aims to parse network connectivity from map images to support route planning and topological question answering (QA)~\cite{feng2025reasonmap,feng2026rewardmap}. However, unlike conventional network analysis over explicit graphs, real-world urban transit networks are typically presented as high-resolution 2D maps~\cite{feng2025reasonmap}. Directly applying vision-language models (VLMs) to such maps encounters a misalignment between visual space and topological structure: spatial adjacency or intersection in pixel space does not imply connectivity in topological space. On dense maps with heavily interwoven lines, this misalignment frequently causes models to misjudge line connectivity, limiting spatial reasoning accuracy.

\begin{figure}[t]
    \centering
    \includegraphics[width=\columnwidth]{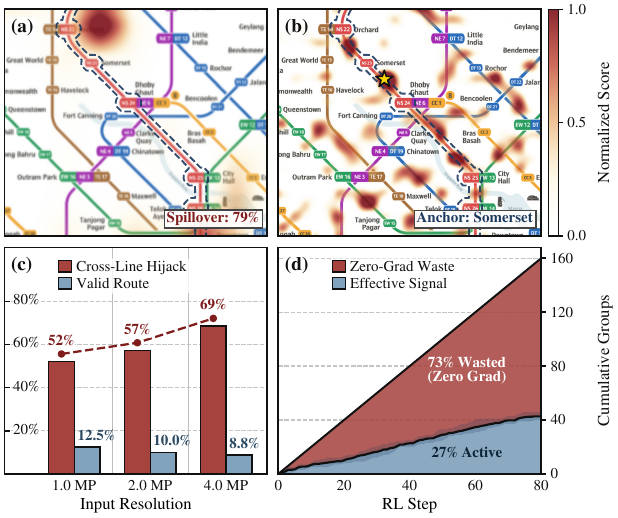}
    \caption{VLM perception and post-training bottlenecks. (a) Full-map attention leaks (dashed: target); (b) zoom features spread to unrelated lines (star: anchor); (c) high resolution worsens hijacks; (d) outcome-RL wastes gradients.}
    \Description{Four-panel motivation figure illustrating full-map attention spillover, local-zoom feature leakage across unrelated lines, cross-line hijacks increasing with input resolution, and zero-gradient rollout waste under outcome-based RL.}
    \label{fig:motivation}
\end{figure}

To mitigate this misalignment, recent studies explore visual interaction and post-training to improve VLM topological understanding~\cite{feng2026rewardmap,li2026peria,zheng2025deepeyes}. Yet they still follow conventional VLM paradigms, treating maps as ordinary images while overlooking their intrinsic topology. For visual perception, directly encoding the full map causes detail blur and line overlap under downsampling, preventing attention from focusing on the target line (Figure~\ref{fig:motivation}(a))~\cite{feng2026rewardmap}. Local zooming or external tools~\cite{li2026peria,zheng2025deepeyes} improve clarity, yet incur high overhead and error accumulation across turns; more importantly, they only enlarge spatial regions while the vision encoder still organizes features by pixel proximity rather than topology (Figure~\ref{fig:motivation}(b)), leaving adjacent yet disconnected lines intermingled at intersections. Consequently, simply raising input resolution sharpens surrounding lines as well, driving cross-line misjudgments even higher (Figure~\ref{fig:motivation}(c)). For post-training, existing methods likewise rely on uniform outcome feedback; yet in multi-hop reasoning, a single error invalidates the route, depriving rollouts of effective gradients (Figure~\ref{fig:motivation}(d)) and hindering error localization and correction.

In fact, within the shared semantic space of a VLM's middle-to-deep layers, cross-modal attention can already align question text with corresponding visual tokens effectively, enabling coarse region localization. Once focused locally on this region, a connected line typically maintains consistent visual appearance across intersections, whereas unrelated crossing lines differ in color or stroke style and diverge from the anchored endpoints. Softly attenuating unrelated lines before encoding mitigates interference.

Motivated by this, we propose a \underline{Topo}logy-\underline{Bound\vphantom{p}}ed framework (\textbf{TopoBound}), combining cross-modal regional focusing and topological soft masking (\textbf{TopoMask}) to reconstruct local views into sparse visual subgraphs. This view highlights connected paths while preserving key semantic and junction context, aligning with path topology. Moreover, because spatial topology reasoning is strictly governed by the network graph, line membership, junction transitions, and directed adjacency order all admit explicit graph verification; yet updating an entire trajectory with uniform feedback lets a single error penalize correct line or junction decisions. To this end, TopoBound adopts multi-stage topological post-training: process supervised fine-tuning eases valid-trajectory scarcity during early exploration, while topology-aware reinforcement learning (\textbf{Topo-GRPO}) routes deterministic graph verification to each decision span, so partially erroneous trajectories yield independent updates.

In summary, our main contributions are as follows:\par\nobreak
\begin{itemize}[leftmargin=*, topsep=3pt, itemsep=2pt, beginpenalty=10000]
    \item \textbf{Sparse Visual Subgraph Reconstruction.} We construct sparse visual subgraphs via cross-modal focusing and \textbf{TopoMask} to suppress crossing-line interference, bridging 2D pixel proximity and 1D path topology in visual representations.
    \item \textbf{Multi-Stage Topological Post-Training.} Building on this, we present \textbf{TopoBound}, which combines process supervised fine-tuning for cold-start stability with \textbf{Topo-GRPO} to route graph verification per decision span, avoiding penalties on correct decisions and improving training efficiency.
    \item \textbf{Extensive Evaluation.} Across public benchmarks, TopoBound improves route planning accuracy by up to 35.9 percentage points, surpassing open-source and mainstream closed-source models with zero-shot transfer to industrial piping diagrams.
\end{itemize}

\section{Related Work}
\label{sec:related}

\subsection{Visual Perception and Map Topology}
General VLMs enhance fine-grained visual reading through dynamic resolution and image tiling~\cite{li2025llavaonevision,zhu2025internvl3,wang2025internvl35,bai2025qwen25vl,bai2025qwen3vl,kimi2025kimivl,gemma2025gemma3}, while spatial reasoning models further strengthen geometric and directional understanding~\cite{ma2025spatialreasoner,li2026spatialladder,remyx2025spacethinker}. Recent urban and spatio-temporal works also align foundation models with spatial layouts and multimodal path graphs~\cite{feng2025citygpt,xu2025mmpath,zhang2026uge}, or purify coupled spatial structures via adaptive normalization before downstream modeling~\cite{xu2026castnorm}. However, on dense 2D maps without explicit graphs such as urban transit maps~\cite{feng2025reasonmap} and industrial piping diagrams~\cite{gupta2025pidqa}, models still face a misalignment between pixel space and path topology: full-map encoding organizes features by pixel proximity and easily confuses disconnected lines at intersections. To address this, recent studies explore search- or attention-guided local cropping~\cite{wu2024vstar,zhang2025vicrop}, RL-driven active zooming and visual drawing~\cite{zheng2025deepeyes,su2025pixelreasoner,wu2025vilasr}, and step-by-step parsing via external vision tools~\cite{li2026peria}. Yet multi-turn tool interaction incurs high overhead and error accumulation, while simply magnifying local views fails to filter crossing lines, leaving adjacent neighbor-line interference unresolved.

\subsection{Post-Training RL for Topology Reasoning}
Enabling VLMs to plan valid routes on dense maps also relies on reasoning post-training. Reinforcement learning with verifiable outcome rewards~\cite{shao2024deepseekmath,deepseek2025r1} is widely used for visual spatial and map-feedback reasoning~\cite{zhang2025eyeswillshut,liu2026spatialssrl,zheng2025deepeyes,su2025pixelreasoner,wu2025vilasr}; however, in route planning and topological question answering, uniform outcome feedback causes a single error to invalidate the entire path, depriving most rollouts of effective gradients. To ease sparsity, RewardMap~\cite{feng2026rewardmap} introduces multi-stage RL with composite detail rewards, while process supervision methods train auxiliary reward models to score intermediate steps~\cite{wang2024mathshepherd,cui2025prime}. Yet collapsing composite scores into one scalar still penalizes correct line or junction decisions, whereas auxiliary reward models incur high cost and bias while ignoring deterministic graph verification. Using graph topology directly for independent step updates without reward models remains open.

\section{Preliminaries}
\label{sec:preliminaries}

\subsection{Problem Formulation}
Given a high-resolution 2D map $I$ and a natural-language question $q$, spatial topology reasoning requires a VLM $\pi_\theta$ to parse network connectivity from $I$ and generate output $y$. The image $I$ implicitly depicts an underlying topology graph $\mathcal{G} = (\mathcal{V}, \mathcal{E})$, where $\mathcal{V}$ denotes entity or junction nodes and $\mathcal{E}$ denotes direct line connections. Accordingly, $y$ must specify a valid route obeying line membership, junction transitions, and directed adjacency order, or answer topological queries such as connectivity and node counting grounded in $\mathcal{G}$. At inference, $\mathcal{G}$ is unavailable and the model must discern connectivity solely from $I$; during training, the known graph $\mathcal{G}^*$ enables deterministic verification of outputs.

\subsection{Visual-Language Encoding and Generation}
A standard VLM $\pi_\theta$ comprises a vision encoder and an $L$-layer multimodal decoder. Given an image $I$, the vision encoder extracts multi-layer features over 2D image patches and maps them into visual tokens arranged on a spatial grid; these visual tokens are then concatenated with the text tokens of question $q$ for cross-modal interaction inside the decoder. At layer $m \in \{1, \dots, L\}$, the cross-modal attention $A^{(m)}$ from text tokens to visual tokens captures the semantic alignment between query terms and local spatial regions of $I$. Conditioned on these fused representations, the model autoregressively generates $y = (y_1, \dots, y_T)$ via $\pi_\theta(y \mid I, q) = \prod_{t=1}^{T} \pi_\theta(y_t \mid I, q, y_{<t})$.

\section{Methodology}
\label{sec:method}

\begin{figure*}[t]
    \centering
    \includegraphics[width=\textwidth]{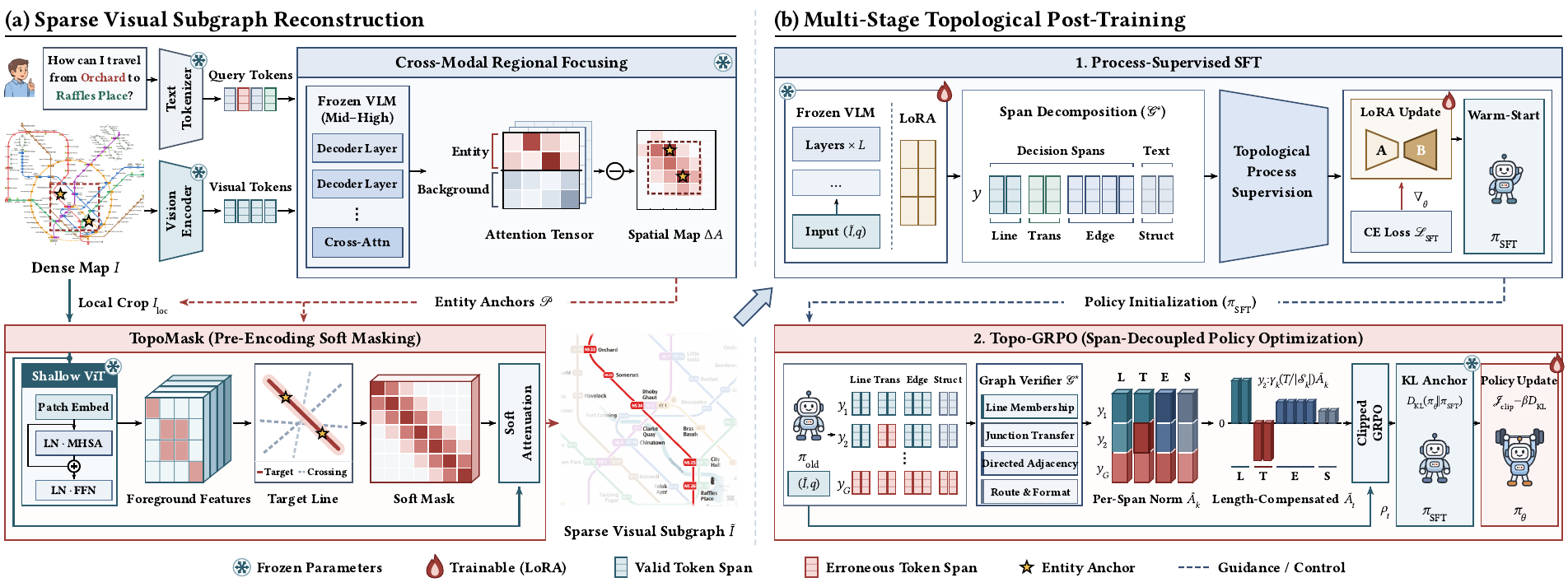}
    \caption{Overview of \textbf{TopoBound}. (a)~\textbf{Sparse Visual Subgraph Reconstruction}: localizes target regions via cross-modal attention and applies TopoMask before encoding to suppress unrelated lines and preserve connected paths. (b)~\textbf{Multi-Stage Topological Post-Training}: warm-starts the policy via process supervised fine-tuning and employs Topo-GRPO to route deterministic graph verification to each decision span for fine-grained updates.}
    \Description{Two-stage framework diagram of TopoBound. Stage (a) shows cross-modal regional focusing extracting entity anchors from background-subtracted attention and TopoMask using shallow ViT foreground features to produce a sparse visual subgraph. Stage (b) shows process-supervised SFT warm-starting Topo-GRPO with graph verification, per-span normalization, length-compensated advantages, clipped GRPO, KL anchoring, and policy update.}
    \label{fig:framework}
\end{figure*}

As illustrated in Figure~\ref{fig:framework}, TopoBound consists of two core modules: (1)~\textbf{Sparse Visual Subgraph Reconstruction}, which focuses locally via cross-modal attention and applies TopoMask before encoding to attenuate unrelated lines and highlight connected paths; and (2)~\textbf{Multi-Stage Topological Post-Training}, which optimizes over these subgraphs via process supervised fine-tuning and Topo-GRPO with graph checks for fine-grained updates.

\subsection{Sparse Visual Subgraph Reconstruction}
\label{sec:subgraph}

\smallskip\noindent\textbf{Cross-Modal Regional Focusing.}
In middle-to-deep decoder layers of a VLM, cross-modal attention $A^{(m)}$ already aligns target entities in question $q$ roughly to their spatial locations on map $I$. However, raw attention is easily biased toward static backgrounds such as borders and titles, whereas the remaining non-entity tokens in $q$ refer to no specific location and attend primarily to background regions. We therefore compute the mean visual attention $A^{(m)}_q$ of entity tokens and $A^{(m)}_b$ of non-entity tokens from $A^{(m)}$, subtracting them and clamping negatives to cancel background bias and retain entity-specific positive responses:
\begin{equation}
\Delta A^{(m)} = \max\!\big(0,\; A^{(m)}_q - A^{(m)}_b\big).
\label{eq:attn-diff}
\end{equation}
Aggregating $\Delta A^{(m)}$ across middle-to-deep layers onto the 2D grid, we extract local peaks as entity anchors $\mathcal{P}$ and crop high-resolution view $I_{\text{loc}}$ from $I$ around $\mathcal{P}$, as detailed in Appendix~\ref{app:focus}.

\smallskip\noindent\textbf{TopoMask.}
Although $I_{\text{loc}}$ focuses on the target region and preserves local details, dense disconnected lines still crowd intersections; directly encoding $I_{\text{loc}}$ still intermingles adjacent features. To address this, TopoMask identifies the target connected line before encoding and softly attenuates non-target structures. Specifically, we separate foreground structures from map background via early vision-encoder feature contrast against background patches. Because a connected line exhibits consistent color locally, we cluster foreground lines into candidate color set $\mathcal{C}$ and match the target line prototype by combining legend swatch $c_{\text{leg}}$ localized via $A^{(m)}$ with target color $c_{\text{sem}}$ predicted from $I_{\text{loc}}$:
\begin{equation}
c^* = \arg\min_{c \in \mathcal{C}}\;\Big(\lambda\,\|c - c_{\text{leg}}\|_2 + (1 - \lambda)\,\|c - c_{\text{sem}}\|_2\Big),
\label{eq:proto-match}
\end{equation}
where $\lambda \in [0, 1]$ balances the two color cues. Based on $c^*$, foreground lines are partitioned into target line set $\Omega_{\text{tgt}}$ and non-target line set $\Omega_{\text{other}}$. However, when line identification errs or a map lacks color cues, directly attenuating other lines would corrupt true topology. Before masking, we therefore introduce a spatial consistency check: letting $d(p)$ denote the Euclidean distance from pixel $p$ to $\Omega_{\text{tgt}}$, we verify whether anchors $p \in \mathcal{P}$ lie close to $\Omega_{\text{tgt}}$; if $\Omega_{\text{tgt}}$ deviates from the anchors, attenuation is relaxed or reverted to $I_{\text{loc}}$, with multi-line union and fallback rules in Appendix~\ref{app:topomask}.

Once verified, we assign each pixel visibility $M(p) \in [0, 1]$ and blend $I_{\text{loc}}$ with light background $c_{\text{bg}}$ to form the sparse visual subgraph $\tilde{I}(p) = M(p)\,I_{\text{loc}}(p) + (1 - M(p))\,c_{\text{bg}}$, where
\begin{equation}
M(p) = \begin{cases}
1,\; p \in \Omega_{\text{tgt}};\quad \alpha_{\text{other}},\; p \in \Omega_{\text{other}}; \\
\alpha_{\text{bg}} + (1 - \alpha_{\text{bg}})\,\operatorname{clip}\!\big(\tfrac{r_{\text{out}} - d(p)}{r_{\text{out}} - r_{\text{in}}},\, 0,\, 1\big),\; \text{otherwise}.
\end{cases}
\label{eq:topomask}
\end{equation}
Here, $\alpha_{\text{other}}, \alpha_{\text{bg}} \in (0, 1)$ set residual visibility for non-target lines and background, and $r_{\text{in}} < r_{\text{out}}$ define transition radii around $\Omega_{\text{tgt}}$. Thus, the target line and nearby node or junction labels remain crisp, while disconnected lines and clutter fade smoothly.

\subsection{Multi-Stage Topological Post-Training}
\label{sec:posttrain}

\smallskip\noindent\textbf{Process Supervised Fine-Tuning.}
With the reconstructed sparse visual subgraph $\tilde{I}$, visual interference from crossing lines is substantially mitigated; however, deriving a valid route still requires satisfying line membership, junction transitions, and directed adjacency order jointly during reasoning. Directly generating the final route lacks explicit step-by-step reasoning and struggles to satisfy these constraints reliably. To this end, we construct process supervision data using graph $\mathcal{G}^*$ as detailed in Appendix~\ref{app:posttrain}, guiding the model to decompose target output $y = (y_1, \dots, y_T)$ into disjoint token spans $\{\mathcal{S}_k\}_{k \in \mathcal{K}}$, where $\mathcal{K} = \{\text{line}, \text{trans}, \text{edge}, \text{struct}\}$ corresponds to those three decision spans and remaining structural text, and fine-tune the model with the standard cross-entropy loss:
\begin{equation}
\mathcal{L}_{\text{SFT}}(\theta) = -\frac{1}{T}\sum_{t=1}^{T} \log \pi_\theta\!\big(y_t \mid \tilde{I}, q, y_{<t}\big).
\label{eq:sft}
\end{equation}
The resulting fine-tuned policy $\pi_{\text{SFT}}$ reliably generates structured valid paths.

\smallskip\noindent\textbf{Topo-GRPO.}
To overcome static imitation and enable autonomous exploration that identifies and corrects plausible yet erroneous connectivity judgments, we initialize from $\pi_{\text{SFT}}$ and adopt group relative policy optimization (GRPO)~\cite{shao2024deepseekmath}. Given $(\tilde{I}, q)$, we sample $G$ candidate trajectories $\{y^{(i)}\}_{i=1}^{G}$ from old policy $\pi_{\theta_{\text{old}}}(\cdot \mid \tilde{I}, q)$, where trajectory $y^{(i)}$ has length $T_i$ and disjoint span partition $\{\mathcal{S}^{(i)}_k\}_{k \in \mathcal{K}}$. However, assigning a single scalar outcome reward allows one local error to depress the entire trajectory's advantage, penalizing already correct line or junction decisions. In fact, node set $\mathcal{V}$ and edge set $\mathcal{E}$ of graph $\mathcal{G}^*$ allow deterministic verification of each topological decision. We thus compute separate verification scores $r^{(i)}_k$ for each $k \in \mathcal{K}$, checking line-membership consistency ($\text{line}$), junction-transition validity ($\text{trans}$), directed adjacency order along intermediate nodes ($\text{edge}$), and overall route and format validity ($\text{struct}$), with scoring rules in Appendix~\ref{app:posttrain}. Group-wise normalization with stabilizer $\delta > 0$ yields independent advantages:
\begin{equation}
\hat{A}^{(i)}_k = \frac{r^{(i)}_k - \operatorname{mean}\!\big(\{r^{(j)}_k\}_{j=1}^{G}\big)}{\operatorname{std}\!\big(\{r^{(j)}_k\}_{j=1}^{G}\big) + \delta}, \quad k \in \mathcal{K}.
\label{eq:span-adv}
\end{equation}

Nevertheless, directly routing $\hat{A}^{(i)}_k$ to span $\mathcal{S}^{(i)}_k$ faces length imbalance: standard GRPO averages token losses by $T_i$, so brief critical decisions like line and junction names occupy few tokens and are easily overwhelmed by long node traces. We thus apply length compensation to assign $\hat{A}^{(i)}_k$ to each token in $\mathcal{S}^{(i)}_k$:
\begin{equation}
\tilde{A}^{(i)}_t = \gamma_k\,\frac{T_i}{|\mathcal{S}^{(i)}_k|}\,\hat{A}^{(i)}_k, \quad t \in \mathcal{S}^{(i)}_k,
\label{eq:len-comp}
\end{equation}
where $\gamma_k > 0$ ($\sum_{k \in \mathcal{K}} \gamma_k = 1$) sets span $k$'s gradient budget, canceling the outer $1/T_i$ average so each decision dimension contributes independently, with stability details in Appendix~\ref{app:posttrain}. Substituting $\tilde{A}^{(i)}_t$ into the clipped GRPO objective updates the policy:
\begin{equation}
\begin{aligned}
\mathcal{J}(\theta) = \mathbb{E}\!\Bigg[&\frac{1}{G}\sum_{i=1}^{G}\frac{1}{T_i}\sum_{t=1}^{T_i}\min\!\Big(\rho^{(i)}_t(\theta)\,\tilde{A}^{(i)}_t, \\
&\operatorname{clip}\!\big(\rho^{(i)}_t(\theta), 1\!-\!\epsilon, 1\!+\!\epsilon\big)\tilde{A}^{(i)}_t\Big) - \beta D_{\mathrm{KL}}(\pi_\theta \| \pi_{\text{SFT}})\Bigg],
\end{aligned}
\label{eq:grpo}
\end{equation}
where $\rho^{(i)}_t(\theta) = \pi_\theta(y^{(i)}_t \mid \tilde{I}, q, y^{(i)}_{<t}) / \pi_{\theta_{\text{old}}}(y^{(i)}_t \mid \tilde{I}, q, y^{(i)}_{<t})$ is the importance ratio, $\epsilon$ is the clipping threshold, and $\beta$ controls KL regularization toward reference policy $\pi_{\text{SFT}}$.

\section{Experiments}
\label{sec:experiments}

\begin{table*}[t]
\centering
\caption{Overall performance on ReasonMap and ReasonMap-Plus.}
\label{tab:main_results}
\definecolor{tbTint}{HTML}{EAF1FB}
\begingroup
\footnotesize
\setlength{\tabcolsep}{11.2pt}
\renewcommand{\arraystretch}{0.96}
\setlength{\aboverulesep}{0.22ex}
\setlength{\belowrulesep}{0.22ex}
\newcommand{\dagm}{\smash{$^{\dagger}$}}
\sbox0{%
\begin{tabular}{lrrrrrrrr}
\toprule
\multirow{3}{*}{\textbf{Method}}
  & \multicolumn{4}{c}{\textbf{ReasonMap} (Route Planning)}
  & \multicolumn{3}{c}{\textbf{ReasonMap-Plus}}
  & \textbf{Overall} \\
\cmidrule(lr){2-5} \cmidrule(lr){6-8} \cmidrule(lr){9-9}
  & \multicolumn{2}{c}{Short (Wtd) $\uparrow$}
  & \multicolumn{2}{c}{Long (Wtd) $\uparrow$}
  & \multicolumn{3}{c}{Wtd Acc (\%) $\uparrow$}
  & \multirow{2}{*}{\textbf{Avg.\ (\%) $\uparrow$}} \\
\cmidrule(lr){2-3} \cmidrule(lr){4-5} \cmidrule(lr){6-8}
  & Acc (\%) & MapScore & Acc (\%) & MapScore & Count & TorF & Overall & \\
\midrule
Seed1.5-VL\dagm & 34.20 & 5.25 & 38.02 & 11.96 & 65.26 & 82.23 & 73.58 & 48.60 \\
GPT-4o\dagm & 41.15 & 6.84 & 42.80 & 13.57 & 59.28 & 69.77 & 64.42 & 49.46 \\
GPT-5\dagm & \textbf{59.98} & \underline{9.48} & \textbf{62.50} & \textbf{19.75} & \textbf{86.40} & \underline{91.60} & \underline{88.95} & \textbf{70.48} \\
\midrule
InternVL3-2B~\cite{zhu2025internvl3} & 0.69 & 0.63 & 0.87 & 0.94 & 25.61 & 48.08 & 36.62 & 12.73 \\
Qwen2.5-VL-3B\dagm~\cite{bai2025qwen25vl} & 8.68 & 2.75 & 7.99 & 3.70 & 22.68 & 53.16 & 37.61 & 18.09 \\
LLaVA-OneVision-7B~\cite{li2025llavaonevision} & 6.68 & 2.23 & 7.81 & 3.86 & 11.39 & 44.58 & 27.64 & 14.04 \\
Kimi-VL-A3B-Thinking\dagm~\cite{kimi2025kimivl} & 5.47 & 2.44 & 5.47 & 3.17 & 18.17 & 50.39 & 33.95 & 14.96 \\
Kimi-VL-A3B-Instruct~\cite{kimi2025kimivl} & 12.33 & 3.53 & 13.45 & 5.95 & 13.47 & 56.95 & 34.76 & 20.18 \\
Qwen2.5-VL-32B\dagm~\cite{bai2025qwen25vl} & 16.49 & 3.88 & 15.71 & 6.84 & 46.96 & 70.14 & 58.32 & 30.17 \\
Qwen2.5-VL-72B\dagm~\cite{bai2025qwen25vl} & 26.65 & 5.09 & 24.22 & 8.80 & 43.46 & 63.36 & 53.21 & 34.69 \\
\midrule
SpatialLadder-3B~\cite{li2026spatialladder} & 2.60 & 2.47 & 3.39 & 3.77 & 19.14 & 50.07 & 34.29 & 13.43 \\
SpaceThinker-3B~\cite{remyx2025spacethinker} & 5.03 & 2.80 & 7.12 & 4.46 & 21.67 & 29.26 & 25.38 & 12.51 \\
Spatial-SSRL-7B~\cite{liu2026spatialssrl} & 7.64 & 3.57 & 4.08 & 4.97 & 41.87 & 48.78 & 45.25 & 18.99 \\
SpatialReasoner-7B~\cite{ma2025spatialreasoner} & 14.50 & 3.97 & 9.11 & 5.58 & 23.44 & 55.79 & 39.29 & 20.97 \\
DeepEyes-7B~\cite{zheng2025deepeyes} & 8.68 & 3.73 & 3.65 & 4.88 & 34.74 & 67.51 & 50.79 & 21.04 \\
PixelReasoner-7B~\cite{su2025pixelreasoner} & 10.42 & 3.91 & 5.12 & 5.21 & 33.58 & 53.99 & 43.58 & 19.71 \\
ViLaSR-7B~\cite{wu2025vilasr} & 10.76 & 3.72 & 5.38 & 4.74 & 2.57 & 45.64 & 23.67 & 13.27 \\
\midrule
Qwen2.5-VL-7B~\cite{bai2025qwen25vl} & 13.19 & 3.91 & 7.20 & 5.43 & 42.00 & 47.39 & 44.64 & 21.68 \\
Qwen2.5-VL-7B + ReasonMap-GRPO\dagm~\cite{feng2025reasonmap} & 26.22 & 5.52 & 26.04 & 9.52 & 37.57 & 52.01 & 44.64 & 32.30 \\
Qwen2.5-VL-7B + REINFORCE++\dagm~\cite{feng2026rewardmap} & 27.17 & 5.68 & 27.60 & 10.12 & 36.82 & 52.79 & 44.64 & 33.14 \\
Qwen2.5-VL-7B + ReMax\dagm~\cite{feng2026rewardmap} & 26.22 & 5.57 & 27.26 & 9.99 & 38.37 & 52.70 & 45.39 & 32.96 \\
Qwen2.5-VL-7B + SFT$\rightarrow$RL\dagm~\cite{feng2026rewardmap} & 28.82 & 5.88 & 30.38 & 10.62 & 55.38 & 65.90 & 60.53 & 39.91 \\
Qwen2.5-VL-7B + Joint-RL\dagm~\cite{feng2026rewardmap} & 29.51 & 6.00 & 29.51 & 10.41 & 68.37 & 66.82 & 67.61 & 42.21 \\
Qwen2.5-VL-7B + RewardMap\dagm~\cite{feng2026rewardmap} & 31.51 & 6.21 & 31.77 & 11.22 & 72.18 & 76.42 & 74.25 & 45.84 \\
\rowcolor{tbTint}\textbf{Qwen2.5-VL-7B + TopoBound (Ours)} & 35.59 & 7.81 & 35.59 & 13.74 & 78.64 & 81.86 & 80.22 & 50.47 \\
\midrule
Gemma-3-4B~\cite{gemma2025gemma3} & 7.73 & 3.05 & 9.81 & 5.71 & 10.37 & 50.39 & 29.97 & 15.84 \\
\rowcolor{tbTint}\textbf{Gemma-3-4B + TopoBound (Ours)} & 9.11 & 3.83 & 9.11 & 5.88 & 62.47 & 50.67 & 56.69 & 24.97 \\
\addlinespace[1.6pt]
InternVL3.5-8B~\cite{wang2025internvl35} & 5.56 & 2.82 & 6.51 & 5.13 & 10.15 & 50.62 & 29.97 & 14.01 \\
\rowcolor{tbTint}\textbf{InternVL3.5-8B + TopoBound (Ours)} & 26.82 & 6.47 & 26.82 & 10.88 & 73.55 & 71.90 & 72.74 & 42.13 \\
\addlinespace[1.6pt]
Qwen3-VL-8B~\cite{bai2025qwen3vl} & 18.06 & 4.64 & 20.40 & 8.22 & 28.40 & 70.14 & 48.85 & 29.10 \\
\rowcolor{tbTint}\textbf{Qwen3-VL-8B + TopoBound (Ours)} & 44.44 & 8.99 & 44.44 & 16.13 & 83.30 & 88.97 & 86.08 & 58.32 \\
\addlinespace[1.6pt]
Qwen3.5-9B~\cite{qwen2026qwen35} & 16.49 & 4.25 & 16.75 & 7.74 & 24.81 & 74.11 & 48.96 & 27.40 \\
\rowcolor{tbTint}\textbf{Qwen3.5-9B + TopoBound (Ours)} & \underline{52.43} & \textbf{9.96} & \underline{52.43} & \underline{18.36} & \underline{86.31} & \textbf{91.97} & \textbf{89.08} & \underline{64.65} \\
\bottomrule
\end{tabular}}%
\usebox0\par\smallskip%
\begin{minipage}{\wd0}\scriptsize\raggedright
$^*$~\textbf{Bold} and \underline{underlined} denote the overall best and second-best results (including closed-source models); $\dagger$~marks official results~\cite{feng2025reasonmap,feng2026rewardmap}. Wtd: difficulty-weighted; TorF: True-or-False; Avg.: mean of Short, Long, and Plus accuracy.
\end{minipage}
\endgroup
\end{table*}

\subsection{Experimental Setup}
\label{sec:setup}

\smallskip\noindent\textbf{Datasets.}
We evaluate core topological reasoning on two urban transit benchmarks, ReasonMap~\cite{feng2025reasonmap} and ReasonMap-Plus~\cite{feng2026rewardmap}, and assess zero-shot cross-domain generalization on industrial piping and instrumentation diagrams (P\&IDs), PIDQA~\cite{gupta2025pidqa}. Both transit benchmarks share high-resolution maps across 30 cities: ReasonMap targets route planning, where Short outputs lines and transfers while Long also counts intermediate stops, whereas ReasonMap-Plus evaluates connectivity and counting QA. To prevent map memorization, we adopt a strict city-disjoint split in which the official 11 unseen cities form the test set with 312 ReasonMap routes and 1,448 ReasonMap-Plus queries, while the remaining 19 cities split into 15 training and 4 validation cities. PIDQA comprises monochrome schematics, from which we sample 400 balanced zero-shot test queries across four task types.

\smallskip\noindent\textbf{Baselines.}
We compare against four baseline families on the transit benchmarks.
\textbf{Closed-source frontier models:} Seed1.5-VL, GPT-4o, and GPT-5.
\textbf{General open-source VLMs:} InternVL3-2B~\cite{zhu2025internvl3}, LLaVA-OneVision-7B~\cite{li2025llavaonevision}, Kimi-VL-A3B~\cite{kimi2025kimivl}, and Qwen2.5-VL~\cite{bai2025qwen25vl} scaled up to 72B.
\textbf{Specialized spatial and active-vision models:} spatial models SpatialLadder~\cite{li2026spatialladder}, SpaceThinker~\cite{remyx2025spacethinker}, Spatial-SSRL~\cite{liu2026spatialssrl}, and SpatialReasoner~\cite{ma2025spatialreasoner}, along with active-vision models DeepEyes~\cite{zheng2025deepeyes}, PixelReasoner~\cite{su2025pixelreasoner}, and ViLaSR~\cite{wu2025vilasr}.
\textbf{Same-backbone map post-training methods:} ReasonMap-GRPO~\cite{feng2025reasonmap}, REINFORCE++, ReMax, SFT$\rightarrow$RL, Joint-RL, and RewardMap~\cite{feng2026rewardmap} on Qwen2.5-VL-7B.
Entries marked $\dagger$ follow official results~\cite{feng2025reasonmap,feng2026rewardmap}, while remaining open-source models are evaluated locally under one protocol. On zero-shot PIDQA, we compare with external VLMs, untuned backbones, and the Neo4j baseline~\cite{gupta2025pidqa}.

\smallskip\noindent\textbf{Evaluation Metrics.}
On ReasonMap, we follow the official evaluation protocol~\cite{feng2025reasonmap,feng2026rewardmap} and adopt three primary metrics for route planning: difficulty-weighted accuracy (Wtd Acc) measures the rate of valid routes (correct endpoints, valid line-stop memberships, and consistent transfers), weighted by city and question difficulty; difficulty-weighted map score (Wtd MapScore) combines route validity with fine-grained matching on lines, transfers, and intermediate stops (max 20 for Short with lines and transfers; max 40 for Long including stop counts); and strict accuracy (Strict Acc) targets Long mode, requiring both route validity and exact intermediate stop counts across all segments. In ablations, we further report conditional transfer-hub validity (HubValid), measuring valid transfer stations among predicted multi-line routes. On ReasonMap-Plus, following~\cite{feng2026rewardmap}, we report map-difficulty-weighted accuracy (Plus Acc) across topological QA queries. On PIDQA, we report overall exact match across all four task types, supplemented by mean absolute error (MAE) and accuracy within $\pm 1$ (Acc@$\pm 1$) on counting tasks and normalized tag-set F1 (TagF1) on value-based queries. Formal metric definitions appear in Appendix~\ref{app:metrics}.

\smallskip\noindent\textbf{Implementation Details.}
We instantiate TopoBound on five open-source VLM backbones of diverse scales and architectures: Qwen2.5-VL-7B~\cite{bai2025qwen25vl}, Qwen3-VL-8B~\cite{bai2025qwen3vl}, Qwen3.5-9B~\cite{qwen2026qwen35}, InternVL3.5-8B~\cite{wang2025internvl35}, and Gemma-3-4B~\cite{gemma2025gemma3}, with adaptation details in Appendix~\ref{app:backbones}, using each untuned backbone as a direct control. All experiments run on four 24GB NVIDIA RTX 4090 GPUs. Across all five backbones, we freeze the vision encoder and projector and fine-tune only the language decoder via 4-bit NF4 LoRA, updating fewer than 1.1\% of total parameters. Two-stage post-training consists of 2 epochs of process supervised fine-tuning followed by 40--80 steps of Topo-GRPO, requiring only 6.6--12.9 GPU-hours per backbone. At inference, we exclude ground-truth graphs $\mathcal{G}^*$ and external visual tools, decoding reconstructed subgraphs via greedy vLLM inference (Appendix~\ref{app:backbones}); complete hyperparameters, algorithm details, and prompt templates appear in Appendices~\ref{app:algo} and~\ref{app:prompts}.

\subsection{Overall Performance}
\label{sec:overall}

Table~\ref{tab:main_results} summarizes the overall results on both transit benchmarks. Existing open-source VLMs struggle on dense maps: even at 72B scale, general models stay below 25\% on ReasonMap Long, while specialized spatial and active-vision models fall mostly under 10\%, showing that scaling parameters or pixel cropping alone cannot resolve topological connectivity. On the same Qwen2.5-VL-7B backbone, TopoBound tunes under 1.1\% of parameters yet lifts the overall average to 50.47\%, beating the strongest baseline RewardMap by 4.63 percentage points. Across the remaining four backbones, TopoBound lifts overall performance, raising topological QA even on fixed-resolution Gemma-3-4B while pushing Qwen3.5-9B to a 64.65\% overall average, well ahead of GPT-4o and Seed1.5-VL and edging past GPT-5 on Short MapScore and ReasonMap-Plus.

\begin{figure}[b]
\centering
\includegraphics[width=\columnwidth]{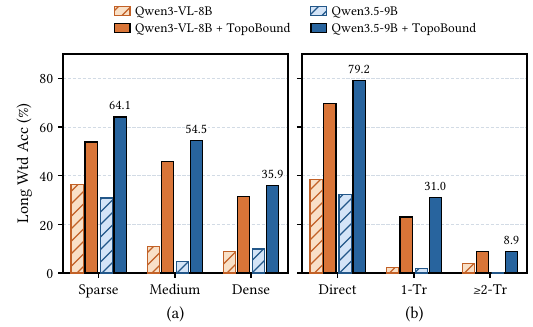}
\caption{ReasonMap accuracy across (a) map density ({\boldmath$<$}6, 6--11, {\boldmath$\ge$}12 lines) and (b) transfer hops (Direct, 1-Tr, {\boldmath$\ge$}2-Tr).}
\label{fig:density_transfer}
\end{figure}

\begin{table*}[t]
\centering
\caption{Controlled ablation on Qwen3-VL-8B across ReasonMap.}
\label{tab:ablation}
\definecolor{tbTint}{HTML}{EAF1FB}
\begingroup
\footnotesize
\setlength{\tabcolsep}{8.80pt}
\renewcommand{\arraystretch}{1.01}
\setlength{\aboverulesep}{0.22ex}
\setlength{\belowrulesep}{0.22ex}
\sbox0{%
\begin{tabular}{lrrrrrrrrrr}
\toprule
\multirow{2}{*}{\textbf{Variant}}
  & \multicolumn{4}{c}{\textbf{Overall} (Wtd) $\uparrow$}
  & \multicolumn{3}{c}{\textbf{Map Density} (Long \%) $\uparrow$}
  & \multicolumn{2}{c}{\textbf{Transfer} (Long \%) $\uparrow$}
  & \textbf{Hub} $\uparrow$ \\
\cmidrule(lr){2-5} \cmidrule(lr){6-8} \cmidrule(lr){9-10} \cmidrule(lr){11-11}
  & Long Acc & S-MS & L-MS & Strict
  & Sparse & Med & Dense & Direct & Trans. & Valid \\
\midrule
Base (Static Full Map) & 20.40 & 4.64 & 8.22 & 3.53 & 36.54 & 10.91 & 8.77 & 38.56 & 2.74 & 14.29 \\
Base + Uniform 2$\times$2 Tiling & 11.46 & 4.54 & 6.58 & 2.88 & 18.38 & 12.12 & 2.19 & 22.71 & 0.51 & 3.94 \\
\midrule
Base + Subgraph Recon.\ Only (Zero-Shot) & 36.11 & 8.15 & 13.94 & 5.77 & 40.26 & \underline{43.33} & 24.38 & 53.70 & 19.01 & 18.42 \\
w/o Regional Focusing (Full Map) & 28.73 & 6.58 & 11.14 & 8.65 & 54.05 & 16.97 & 7.67 & 47.71 & 10.27 & 20.74 \\
w/o TopoMask (Raw Local Crops) & 42.62 & 8.84 & 15.76 & \underline{14.10} & \textbf{54.70} & 40.91 & 29.04 & 68.84 & 17.12 & 19.21 \\
w/o Consistency Gate (Clean Maps) & 43.92 & \underline{8.93} & 15.88 & 13.78 & 53.39 & \textbf{45.76} & \underline{30.41} & 68.49 & \underline{20.03} & \textbf{22.52} \\
\midrule
w/o Stage-1 SFT (R1-Zero) & 36.46 & 8.14 & 12.41 & 1.28 & 38.73 & \underline{43.33} & 27.40 & 57.22 & 16.27 & 17.90 \\
w/o Stage-2 RL (Process-SFT Only) & 43.75 & 8.82 & 15.77 & 13.46 & 52.95 & \textbf{45.76} & \underline{30.41} & 68.84 & 19.35 & 20.26 \\
w/o Span Decoupling (0/1 Outcome GRPO) & 44.27 & 8.84 & \underline{16.08} & \textbf{14.42} & \underline{54.27} & \textbf{45.76} & \underline{30.41} & \underline{69.19} & \underline{20.03} & 20.92 \\
w/o Length Compensation & \textbf{44.79} & 8.92 & 15.98 & 13.78 & \textbf{54.70} & \textbf{45.76} & \textbf{31.51} & \textbf{69.54} & \textbf{20.72} & \underline{22.22} \\
\rowcolor{tbTint}\textbf{TopoBound (Full, Ours)} & \underline{44.44} & \textbf{8.99} & \textbf{16.13} & 13.46 & 53.83 & \textbf{45.76} & \textbf{31.51} & \textbf{69.54} & \underline{20.03} & \underline{22.22} \\
\midrule
Degraded Maps (Gate Off)$^\ddagger$ & 42.27 & 8.80 & 15.60 & 11.86 & 49.89 & 46.06 & 29.32 & 64.96 & 20.21 & 21.43 \\
Wrong-Line Mask (Gate On)$^\ddagger$ & 44.44 & 8.91 & 15.94 & 12.82 & 54.70 & 44.24 & 31.78 & 68.13 & 21.40 & 22.22 \\
Wrong-Line Mask (Gate Off)$^\ddagger$ & 38.28 & 8.20 & 14.49 & 11.22 & 50.98 & 39.39 & 21.37 & 61.62 & 15.58 & 18.52 \\
\bottomrule
\end{tabular}}%
\usebox0\par\smallskip%
\begin{minipage}{\wd0}\scriptsize\raggedright
$^*$~\textbf{Bold}/\underline{underlined}: best/second-best among clean variants; $\ddagger$~marks stress tests (excluded from ranking). Wtd: difficulty-weighted; S-MS/L-MS: Short/Long MapScore; Med: Medium; Trans.: Transfer; Hub Valid: conditional transfer-hub validity (\%).
\end{minipage}
\endgroup
\end{table*}

\begin{figure*}[t]
\centering
\includegraphics[width=\textwidth]{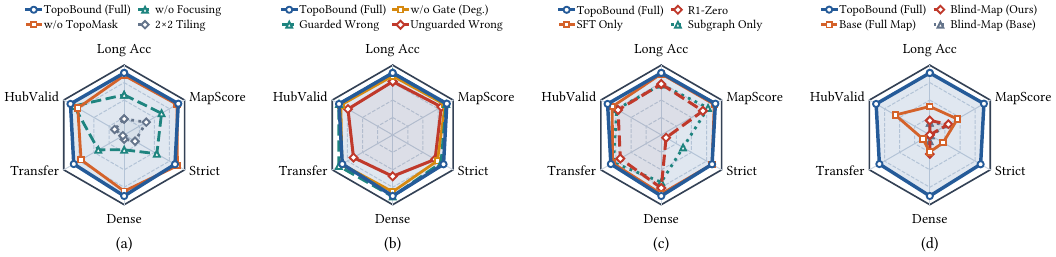}
\caption{Ablation radar comparison on Qwen3-VL-8B across six topological dimensions: (a) visual subgraph reconstruction, (b) spatial consistency gate, (c) multi-stage post-training, and (d) visual grounding control.}
\label{fig:ablation_radar}
\end{figure*}

Figure~\ref{fig:density_transfer} further breaks down these gains across map density and transfer hops. As maps grow denser, untuned backbones drop sharply to roughly 10\%, whereas TopoBound raises dense-map accuracy up to 35.9\%; the gap widens further on transfer queries, where untuned backbones rarely complete transfers while TopoBound lifts single-transfer accuracy to 31.0\% and achieves substantial gains from zero on multi-hop routes up to 8.9\%. These results show that TopoBound significantly strengthens visual topology reasoning of compact open-source models on complex real-world urban maps; significance tests and per-city breakdowns appear in Appendix~\ref{app:sig_city}.

\subsection{Ablation Study}
\label{sec:ablation}

Table~\ref{tab:ablation} and Figure~\ref{fig:ablation_radar} break down the role of each core module in TopoBound. Within visual subgraph reconstruction, cross-modal regional focusing plays the decisive role: uniform $2{\times}2$ tiling breaks cross-region connectivity and nearly halves base accuracy, while removing regional focusing drops dense-map accuracy by three-quarters. Enabling sparse visual subgraph reconstruction alone lifts base accuracy by over 70\% without fine-tuning, whereas removing TopoMask noticeably lowers transfer accuracy and junction-hub validity. Under faulty masks, the spatial consistency gate preserves original accuracy, whereas disabling it causes dense-map accuracy to drop by nearly a third. Furthermore, the blind-map control in Figure~\ref{fig:ablation_radar}(d) shows that removing map inputs collapses both TopoBound and the untuned base to roughly 10\% with zero transfer and hub validity, confirming visual grounding over text priors.

Both stages of topological post-training are indispensable. As shown in Figure~\ref{fig:ablation_radar}(c), skipping process supervision for direct RL (R1-Zero) collapses exact-stop strict accuracy near zero, confirming that fine-grained step tracking needs a structured warm-start. Following Stage-1 supervision with Topo-GRPO further raises fine-grained route scores and hub validity; although some RL ablations sit within random variance on single-run overall accuracy, full TopoBound achieves the best balance across both MapScores, hub validity, lower stop hallucination, and training gradient stability in Figure~\ref{fig:stability_robustness}(a). Further module and supervision checks appear in Appendix~\ref{app:ablation_extra}, with cross-backbone RL verification in Appendix~\ref{app:cross_rl}.

\begin{table*}[t]
\centering
\caption{Zero-shot cross-domain performance on monochrome industrial schematics.}
\label{tab:pidqa}
\definecolor{tbTint}{HTML}{EAF1FB}
\begingroup
\footnotesize
\setlength{\tabcolsep}{7.80pt}
\renewcommand{\arraystretch}{0.96}
\setlength{\aboverulesep}{0.22ex}
\setlength{\belowrulesep}{0.22ex}
\sbox0{%
\begin{tabular}{lrrrrrrrrrr}
\toprule
\multirow{2}{*}{\textbf{Method}}
  & \textbf{Sp.-Conn}
  & \multicolumn{3}{c}{\textbf{Count}}
  & \multicolumn{3}{c}{\textbf{Spatial-Count}}
  & \multicolumn{2}{c}{\textbf{Value-Based}}
  & \textbf{Overall} \\
\cmidrule(lr){2-2} \cmidrule(lr){3-5} \cmidrule(lr){6-8} \cmidrule(lr){9-10} \cmidrule(lr){11-11}
  & Exact $\uparrow$
  & Exact $\uparrow$ & @$\pm$1 $\uparrow$ & MAE $\downarrow$
  & Exact $\uparrow$ & @$\pm$1 $\uparrow$ & MAE $\downarrow$
  & Exact $\uparrow$ & TagF1 $\uparrow$
  & \textbf{Exact $\uparrow$} \\
\midrule
InternVL3-2B~\cite{zhu2025internvl3} & 49.00 & 10.00 & 23.00 & 6.17 & 27.00 & 58.00 & 12.42 & 0.00 & 0.90 & 21.50 \\
LLaVA-OneVision-7B~\cite{li2025llavaonevision} & 48.00 & 14.00 & 32.00 & 3.13 & 25.00 & 60.00 & 1.88 & 1.00 & 2.41 & 22.00 \\
Kimi-VL-A3B-Instruct~\cite{kimi2025kimivl} & 41.00 & 19.00 & 41.00 & 3.09 & 20.00 & 46.00 & 4.45 & 7.00 & 5.70 & 21.75 \\
SpatialLadder-3B~\cite{li2026spatialladder} & \textbf{56.00} & 16.00 & \textbf{51.00} & 2.55 & 3.00 & 53.00 & 1.44 & 0.00 & 0.67 & 18.75 \\
SpaceThinker-3B~\cite{remyx2025spacethinker} & 50.00 & 14.00 & 33.00 & 3.51 & 41.00 & 93.00 & 0.74 & 8.00 & 2.00 & 28.25 \\
Spatial-SSRL-7B~\cite{liu2026spatialssrl} & 50.00 & \underline{20.00} & 43.00 & 2.47 & \underline{44.00} & \underline{96.00} & \textbf{0.61} & 8.00 & 5.90 & \underline{30.50} \\
SpatialReasoner-7B~\cite{ma2025spatialreasoner} & 51.00 & 17.00 & 44.00 & 2.61 & 41.00 & 89.00 & 0.81 & 4.00 & 5.57 & 28.25 \\
ViLaSR-7B~\cite{wu2025vilasr} & 40.00 & 13.00 & 31.00 & 3.48 & 4.00 & 23.00 & 8.11 & 2.00 & 1.67 & 14.75 \\
\midrule
Gemma-3-4B~\cite{gemma2025gemma3} & 49.00 & 19.00 & \underline{45.00} & 2.89 & 13.00 & 41.00 & 3.49 & 2.00 & 1.00 & 20.75 \\
\rowcolor{tbTint}\textbf{Gemma-3-4B + TopoBound (Ours)} & 50.00 & 16.00 & 41.00 & \textbf{2.00} & 43.00 & 94.00 & 0.64 & 0.00 & 11.42 & 27.25 \\
\addlinespace[1.6pt]
Qwen2.5-VL-7B~\cite{bai2025qwen25vl} & 51.00 & \textbf{21.00} & 44.00 & 2.59 & 42.00 & \underline{96.00} & 0.63 & 6.00 & 0.50 & 30.00 \\
\rowcolor{tbTint}\textbf{Qwen2.5-VL-7B + TopoBound (Ours)} & 47.00 & 12.00 & 40.00 & 2.37 & 35.00 & \textbf{97.00} & 0.69 & 7.00 & 23.31 & 25.25 \\
\addlinespace[1.6pt]
InternVL3.5-8B~\cite{wang2025internvl35} & 38.00 & 13.00 & 30.00 & 3.68 & 3.00 & 13.00 & 29.44 & 6.00 & 3.33 & 15.00 \\
\rowcolor{tbTint}\textbf{InternVL3.5-8B + TopoBound (Ours)} & \underline{52.00} & 17.00 & \underline{45.00} & \underline{2.06} & \underline{44.00} & 95.00 & 0.72 & 4.00 & \underline{33.50} & 29.25 \\
\addlinespace[1.6pt]
Qwen3-VL-8B~\cite{bai2025qwen3vl} & 22.00 & 14.00 & 33.00 & 11.67 & 0.00 & 5.00 & 38.65 & \underline{9.00} & 13.94 & 11.25 \\
Qwen3-VL-8B + Comp.\ Scalar GRPO & 51.00 & 11.00 & 40.00 & 2.64 & 41.00 & \underline{96.00} & 0.64 & 6.00 & 14.58 & 27.25 \\
\rowcolor{tbTint}\textbf{Qwen3-VL-8B + TopoBound (Ours)} & 51.00 & 13.00 & 41.00 & 2.60 & 41.00 & \underline{96.00} & 0.64 & 7.00 & 15.07 & 28.00 \\
\addlinespace[1.6pt]
Qwen3.5-9B~\cite{qwen2026qwen35} & 11.00 & 12.00 & 25.00 & 15.68 & 4.00 & 9.00 & 32.71 & 7.00 & 10.70 & 8.50 \\
\rowcolor{tbTint}\textbf{Qwen3.5-9B + TopoBound (Ours)} & 50.00 & 13.00 & 43.00 & 2.44 & \textbf{45.00} & 94.00 & \underline{0.62} & \textbf{34.00} & \textbf{62.09} & \textbf{35.50} \\
\bottomrule
\end{tabular}}%
\usebox0\par\smallskip%
\begin{minipage}{\wd0}\scriptsize\raggedright
$^*$~Evaluated on PIDQA~\cite{gupta2025pidqa}; \textbf{bold}/\underline{underlined}: best/second-best per column. Sp.-Conn: Spatial-Connectivity; @$\pm$1: accuracy within $\pm 1$ (Acc@$\pm 1$, \%); MAE: mean absolute error; TagF1: normalized tag-set F1 (\%); Exact: exact match (\%); Comp.\ Scalar GRPO: composite scalar GRPO.
\end{minipage}
\endgroup
\end{table*}

\subsection{Generalization Analysis}
\label{sec:generalization}

Table~\ref{tab:pidqa} reports zero-shot cross-domain generalization results on monochrome industrial piping diagrams, PIDQA~\cite{gupta2025pidqa}. Because industrial schematics contain no line-color cues, the spatial consistency gate automatically reverts to pure regional focusing without applying any color mask. Even when tuned solely on urban transit maps, all five backbones with TopoBound surpass the 25.10\% official Neo4j graph baseline~\cite{gupta2025pidqa}; Qwen3.5-9B reaches 35.50\% overall accuracy, over four times its untuned base and clearly leading all external open-source VLMs. On value-based equipment-tag extraction requiring exact pipe-node reading, every backbone improves TagF1, with four achieving multi-fold gains and reaching up to 62.09\%, while span-decoupled training still outperforms composite scalar GRPO on Qwen3-VL-8B.

Across tasks, gains are sharpest on spatial counting and connectivity. Under dense monochrome piping, untuned backbones suffer severe count drift and connectivity collapse; TopoBound cuts spatial-counting error by over 97\% relative on InternVL3.5-8B and Qwen3 models, holding MAE at most 0.72 and Acc@$\pm 1$ at least 94\% across all five backbones while lifting connectivity up to over four-fold on weak bases. Even on Qwen2.5-VL-7B, where exact counting softens slightly, it lowers general Count MAE, reaches top spatial Acc@$\pm 1$, and lifts TagF1 over forty-fold. These cross-task results confirm color-independent visual topology reasoning; qualitative cross-modal focusing heatmaps, localized pipe-valve topology subgraphs, and zero-shot cases appear in Appendix~\ref{app:pidqa_vis}.

\subsection{Stability and Robustness Analysis}
\label{sec:stability}

\begin{figure}[t]
\centering
\includegraphics[width=\columnwidth,trim=4pt 0pt 1pt 5pt,clip]{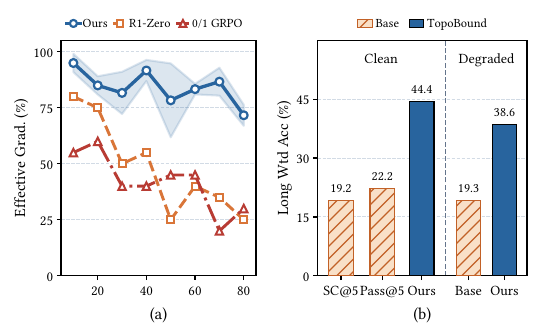}
\caption{Stability and robustness on Qwen3-VL-8B: (a) effective update rate across RL variants (shaded: 3-seed std) and (b) multi-sample decoding and degradation tests.}
\label{fig:stability_robustness}
\end{figure}

Figure~\ref{fig:stability_robustness}(a) tracks effective update rates across RL variants. Binary-outcome 0/1 GRPO and SFT-free R1-Zero steadily lose effective gradients in late training, dropping below 30\% on average; through deterministic graph verification, Topo-GRPO sustains roughly 80\% active updates across three seeds with final accuracy std below 0.5 percentage points. Parameter sweeps show low sensitivity to core hyperparameters: varying TopoMask non-target residual visibility $\alpha_{\text{other}}$ across 0.20--0.60 holds accuracy within 44.4\%--45.6\% while beating hard erasure and raw crops on transfers and hubs, and Topo-GRPO's KL coefficient $\beta$ stays steady near its default.

In Figure~\ref{fig:stability_robustness}(b), even with five times the decoding samples, five-sample majority voting SC@5 and oracle best-of-five Pass@5 on the untuned base remain under half of greedy TopoBound, ruling out multi-sample decoding gains. Under unseen JPEG compression and warm shift, TopoBound reaches 38.6\% accuracy, retaining nearly 90\% of clean performance and doubling the degraded base. Complete sweeps and backbone costs appear in Appendix~\ref{app:sens_eff}.

\subsection{Mechanism Analysis}
\label{sec:mechanism}

\begin{figure}[t]
\centering
\includegraphics[width=\columnwidth]{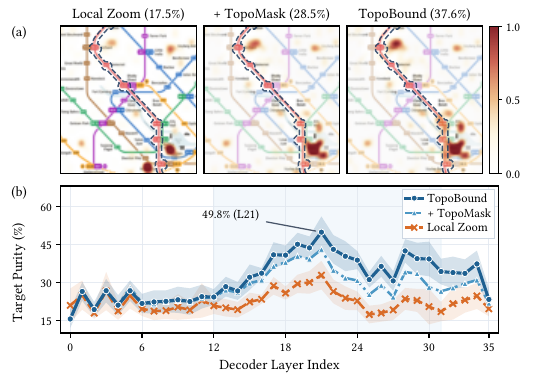}
\caption{Internal attention distributions on Qwen3-VL-8B. (a)~Attention heatmaps and target purity on Singapore's downtown North-South Line (dashed: target); (b)~mean purity across all six intersecting hub lines over 36 decoder layers (blue: focusing window; shading: cross-line standard error).}
\label{fig:mechanism}
\end{figure}

To uncover how TopoBound suppresses cross-line interference, Figure~\ref{fig:mechanism} analyzes internal decoder attention via target purity, defined as the share of attention falling on the target connected line. In Figure~\ref{fig:mechanism}(a), crossing lines heavily disperse attention under local zoom, keeping purity below 20\%; fading unrelated lines before encoding via TopoMask raises the frozen base by over 60\% relative, while topological post-training under a frozen vision encoder refines decoder alignment and more than doubles purity on the same view. Across all six intersecting hub lines in Figure~\ref{fig:mechanism}(b), every line gains steadily in the middle-to-deep window, where pre-encoding masking provides roughly 60\% of the gain and LoRA provides 40\%, showing complementary rather than redundant roles.

Figure~\ref{fig:mechanism}(b) further reveals a clear three-stage depth profile across the 36 decoder layers. In shallow layers 0 to 11, early blocks aggregate local visual patches and all three curves nearly coincide; entering layers 12 to 31 for cross-modal semantic reasoning, the curves diverge sharply, with TopoBound lifting mean purity nearly 60\% relative over local zoom and peaking near 50\% at layer 21; in final layers 32 to 35, purity recedes across all methods as representations shift toward next-token prediction. This rise-and-fall profile directly explains why probing middle-to-deep layers captures the cleanest focusing signal, avoiding both shallow patch noise and late next-token output projection drift.

\subsection{Error Analysis}
\label{sec:error_analysis}

\begin{table}[t]
\centering
\caption{Unweighted error breakdown on ReasonMap Long across backbones, transfer hops, and map scripts.}
\label{tab:error_analysis}
\definecolor{tbTint}{HTML}{EAF1FB}
\begingroup
\footnotesize
\setlength{\tabcolsep}{4.30pt}
\renewcommand{\arraystretch}{1.06}
\sbox0{%
\begin{tabular}{@{}lrrrrrrr@{}}
\toprule
 & \multicolumn{2}{c}{\textbf{Route Quality}} & \multicolumn{4}{c}{\textbf{Error Type}} & \\
\cmidrule(lr){2-3} \cmidrule(lr){4-7}
\textbf{Setting} & \textbf{Valid$\uparrow$} & \textbf{Exact$\uparrow$} & \textbf{Line$\downarrow$} & \textbf{Miss$\downarrow$} & \textbf{Hub} & \textbf{Stop} & \textbf{DecAcc$\uparrow$} \\
\midrule
Qwen2.5-VL-7B & 9.29 & 0.64 & 69.87 & 15.06 & 0.00 & 8.65 & 48.08 \\
\rowcolor{tbTint} \quad + TopoBound & \textbf{41.67} & \textbf{10.58} & \textbf{23.72} & \textbf{5.13} & 27.24 & 31.09 & \textbf{82.05} \\
Qwen3-VL-8B & 27.24 & 3.53 & 48.08 & 24.04 & 0.32 & 23.72 & 53.53 \\
\rowcolor{tbTint} \quad + TopoBound & \textbf{50.32} & \textbf{13.46} & \textbf{21.15} & \textbf{5.13} & 23.08 & 36.86 & \textbf{87.18} \\
Qwen3.5-9B & 23.08 & 3.85 & 55.13 & 15.71 & 2.56 & 19.23 & 61.54 \\
\rowcolor{tbTint} \quad + TopoBound & \textbf{59.29} & \textbf{19.55} & \textbf{9.62} & \textbf{3.85} & 27.24 & 39.74 & \textbf{91.67} \\
\midrule
Direct (0-Tr) & 89.44 & 35.40 & 8.07 & 0.00 & 2.48 & 54.04 & 91.30 \\
1-Transfer & 31.01 & 3.10 & 10.85 & 9.30 & 48.84 & 27.91 & 90.70 \\
$\ge$2-Transfer & 4.55 & 0.00 & 13.64 & 0.00 & 81.82 & 4.55 & 100.00 \\
\midrule
Latin (9 cities) & 65.67 & 24.03 & 4.29 & 3.00 & 27.04 & 41.63 & 93.99 \\
CJK (2 cities) & 40.51 & 6.33 & 25.32 & 6.33 & 27.85 & 34.18 & 84.81 \\
\bottomrule
\end{tabular}}%
\usebox0\par\smallskip%
\begin{minipage}{\wd0}\scriptsize\raggedright
$^*$~All values in \%. Top: backbone comparison (\textbf{bold} improves over base); middle/bottom: Qwen3.5-9B + TopoBound by transfer hops (0-Tr: direct) and script (CJK: Chinese-script cities). Line/Miss/Hub: line error, missed transfer, invalid hub; Stop: stop-count error on valid routes; DecAcc: transfer decision accuracy. Remaining minor invalid cases (0.32\%--5.77\%, mainly on untuned bases) are transfer chain breaks or mid-segment line errors.
\end{minipage}
\endgroup
\end{table}

To diagnose output failure modes, we verify predicted routes step by step against the ground-truth graph. With zero parsing failures, remaining errors fall primarily into four types: line errors, missed transfers, invalid transfer hubs, and stop-count errors on valid routes. As shown in the top half of Table~\ref{tab:error_analysis}, over half of untuned base failures stem from line errors and missed transfers, leaving transfer decision accuracy DecAcc below 62\%. Adding TopoBound cuts line errors by more than half across all three backbones, lowers missed transfers to at most 5.13\%, and raises DecAcc above 82\%, driving large gains in both valid and exact route rates.

The lower half of Table~\ref{tab:error_analysis} exposes two remaining bottlenecks. Across transfer depths, multi-hop queries rarely miss transfers and keep line errors under 14\%, yet invalid hub rates climb from 2.48\% to 81.82\% as transfers increase. Closer inspection shows that 94.1\% of invalid hubs are not fabricated names, but real neighboring stations on one of the two target lines. Without an explicit graph at inference, a single forward pass still struggles to pinpoint shared transfer stations across dense parallel downtown lines or uncover unmentioned bridge lines. Moreover, nearly 60\% of stop-count errors on valid routes stay within two stops, reflecting sequential counting drift along dense corridors. Across scripts, Latin and unseen Chinese-script (CJK) cities show nearly identical hub errors, whereas CJK incurs 21 percentage points higher line error, indicating that transfer reasoning generalizes across scripts while dense small Chinese labels remain limited by the frozen vision encoder. End-to-end success and failure route cases on unseen maps appear in Appendix~\ref{app:case_study}.

\section{Conclusion}
\label{sec:conclusion}

We introduced TopoBound for visual topology reasoning on dense maps, tackling pixel-proximity interference and sparse post-training gradients. Before visual encoding, TopoBound combines cross-modal regional focusing with TopoMask to isolate connected target subgraphs; during post-training, it pairs lightweight LoRA with process supervision and span-decoupled reinforcement learning for topological alignment. On urban transit benchmarks, TopoBound brings steady gains across five open-source backbones, enabling compact open-source models to surpass mainstream closed-source systems, and transfers zero-shot to monochrome industrial piping diagrams. Future work will explore lightweight multi-step visual search to locate shared hubs across dense parallel corridors, alongside higher-resolution multilingual vision encoders to improve reading of densely packed small-font station labels.

\bibliographystyle{ACM-Reference-Format}
\bibliography{sections/references}

\clearpage
\appendix

\section{Implementation Details of TopoBound}
\label{app:details}

\subsection{Cross-Modal Regional Focusing Details}
\label{app:focus}
On the frozen base VLM with LoRA disabled, we probe full-attention decoder layers spanning $33\%$--$88\%$ of decoder depth $L$. Prefill halts after the last probed layer with no text generation or external tools. Within each probed layer, we extract visual attention for tokens matching the tokenized origin and destination names and weight each token by spatial sharpness $\sqrt{1 + \text{peak/mean}}$ to downweight generic suffixes. Each attention map is smoothed with a $3\times 3$ Gaussian kernel, peak-normalized to $[0, 1]$, and aggregated across layers by averaging the cross-layer mean and median equally. Greedy non-maximum suppression then extracts spatially separated peaks as entity anchors $\mathcal{P}$ using a suppression radius of $0.12$ times the map span and a peak floor of $0.35\times\max$, from which we crop $I_{\text{loc}}$. On maps exceeding $8$ megapixels (MP), we first pool peaks over an overlapping $2\times 2$ grid of $0.56\times 0.56$ tiles so dense labels stay legible. Under serving engines like vLLM that hide attention weights, hierarchical log-odds screening over the frozen backbone replaces attention peaks to locate equivalent anchors.

\subsection{TopoMask Foreground Separation and Consistency Criteria}
\label{app:topomask}
To separate map foreground strokes from the background without an external segmenter, we extract pre-merge patch features $\mathbf{h}_j$ from block~4 of the frozen vision encoder (ViT). We then compute each patch's cosine distance to the median background feature $\bar{\mathbf{h}}_{\text{bg}}$ across $I_{\text{loc}}$ via $g_j = 1 - \cos(\mathbf{h}_j, \bar{\mathbf{h}}_{\text{bg}})$. Quantile-normalizing $g_j$ between its $45$th and $85$th percentiles into $z_j \in [0, 1]$ and applying $\sigma(4.5(z_j - 0.35))$ yields the foreground mask. On foreground strokes within the central $[0.18, 0.82]$ region of $I_{\text{loc}}$, we cluster candidate line colors $\mathcal{C}$ via RGB histograms with bin width $16$ and chroma at least $22$; dark text labels with chroma below $32$ and $\max(\text{RGB}) < 135$ are filtered out beforehand. Target prototypes are matched by Eq.~\eqref{eq:proto-match} using $\lambda = 0.65$ and RGB Euclidean tolerance $54$, with semantic color $c_{\text{sem}}$ read from $I_{\text{loc}}$ via a short color prompt. When no reliable legend swatch is found, matching falls back to $\lambda = 0$, and for neutral-colored lines it selects the dominant low-chroma cluster. On multi-line transfer queries over lines $\{1, \dots, R\}$, each prototype $c^{*(r)}$ is matched separately and merged via $\Omega_{\text{tgt}} = \bigcup_{r=1}^{R}\Omega_{\text{tgt}}^{(r)}$.

Before applying the mask, the spatial consistency gate verifies whether the matched region agrees with the entity anchors. Letting $s_{\text{loc}}$ denote the longer side of $I_{\text{loc}}$, we compute the fraction of anchors $p \in \mathcal{P}$ satisfying $d(p) \le 0.14\,s_{\text{loc}}$ to $\Omega_{\text{tgt}}$. Full attenuation with $\alpha_{\text{other}} = 0.36$ and $\alpha_{\text{bg}} = 0.35$ applies when all anchors are supported, whereas partial support relaxes residual visibility to at least $0.65$ for non-target lines and $0.60$ for the background. If no anchor is supported, the map is monochrome, or mask coverage falls outside $[0.04\%, 40\%]$, TopoMask safely reverts to $I_{\text{loc}}$. In Eq.~\eqref{eq:topomask}, we set transition radii $r_{\text{in}} = 0.068\,s_{\text{loc}}$ and $r_{\text{out}} = 0.118\,s_{\text{loc}}$, with background color $c_{\text{bg}} = (250, 250, 250)$.

\subsection{Post-Training Supervision and Topo-GRPO Details}
\label{app:posttrain}
Process SFT targets are synthesized automatically from training-split graphs $\mathcal{G}^*$ with zero manual annotation. Each sample pairs $\tilde{I}$ with a three-line check of start lines, end lines, and transfer hubs, followed by a route JSON of segment lines, hubs, and ordered intermediate stops. Character offsets partition each output deterministically into disjoint token spans $\{\mathcal{S}_k\}_{k \in \mathcal{K}}$, further splitting $\mathcal{S}_{\text{trans}}$ into transfer-decision tokens $\mathcal{S}_{\text{tr}}$ and junction-hub tokens $\mathcal{S}_{\text{hub}}$. During training, we freeze the vision encoder and projector and inject 4-bit NF4 LoRA of rank $16$ and scaling $32$ into all linear layers of the large language model (LLM) decoder. In Eq.~\eqref{eq:sft}, standard cross-entropy is applied uniformly over target tokens. All runs use Python~3.12, PyTorch~2.10.0, Transformers~5.5.4, ms-swift~4.5.2, and vLLM~0.18.1 with random seeds $\{42, 123, 2026\}$ and default seed $42$.

In Topo-GRPO, we sample $G = 4$ rollouts per prompt with clipping bound $\epsilon = 0.2$ and KL coefficient $\beta = 8 \times 10^{-3}$. For each parseable rollout $y^{(i)}$, deterministic verification against $\mathcal{G}^* = (\mathcal{V}, \mathcal{E})$ assigns four decoupled rewards:
{\small
\begin{equation}
\begin{aligned}
r^{(i)}_{\text{line}} &\!=\! 0.65\,F_{\text{inc}}\!+\!0.35\,I_{\text{seg}}\!-\!0.25\,\mathbb{I}_{\text{hall}}\!+\!0.10\,\mathbb{I}_{\text{clean}}, \\
r^{(i)}_{\text{edge}} &\!=\! \omega_{\text{v}}\,F_{\text{edge}}\!+\!0.55\,\mathbb{I}_{\text{strict}}\!-\!0.35\,\rho_{\text{hij}}\!-\!p_{\text{fake}}\!-\!p_{\text{rev}}\!-\!p_{\text{empty}}, \\
r^{(i)}_{\text{struct}} &\!=\! 0.70\,v^{(i)}\!+\!0.30\,b_{\text{stage}}\!+\!0.45\,F_{\text{inc}}\!+\!b_{\text{ep}}\!+\!b_{\text{opt}}\!-\!p_{\text{viol}}.
\end{aligned}
\end{equation}%
}%
On the line dimension, $r^{(i)}_{\text{line}}$ combines endpoint-line incidence F1 $F_{\text{inc}}$ and segment-endpoint validity $I_{\text{seg}}$, while penalizing hallucinated lines $\mathbb{I}_{\text{hall}}$ and rewarding clean valid routes $\mathbb{I}_{\text{clean}}$. On the edge dimension, $r^{(i)}_{\text{edge}}$ computes ordered adjacency F1 $F_{\text{edge}}$ over $\mathcal{E}$, weighted by $\omega_{\text{v}}{=}1.0$ on valid routes where $v^{(i)}{=}1$ and $0.45$ otherwise. It also adds an exact-stop bonus $\mathbb{I}_{\text{strict}}$ and deducts cross-line hijack fraction $\rho_{\text{hij}}$ along with penalties for fabricated stops $p_{\text{fake}}$, reversals $p_{\text{rev}}$, and empty stop lists $p_{\text{empty}}$. On the structural dimension, $r^{(i)}_{\text{struct}}$ combines overall validity $v^{(i)} \in \{0, 1\}$, $F_{\text{inc}}$, and bonuses for stage completion $b_{\text{stage}}$, endpoint grounding $b_{\text{ep}}$, and transfer optimality $b_{\text{opt}}$, minus hard violation penalty $p_{\text{viol}}$. On the transfer dimension, $r^{(i)}_{\text{trans}}$ splits into transfer-necessity score $r^{(i)}_{\text{tr}} \in \{1.0, 0.35, -0.60\}$ on $\mathcal{S}_{\text{tr}}$ and per-hub average $r^{(i)}_{\text{hub}} \in [-0.75, 1.0]$ on $\mathcal{S}_{\text{hub}}$. On direct routes where $\mathcal{S}_{\text{hub}} = \emptyset$, $\gamma_{\text{hub}}$ folds into $\gamma_{\text{tr}}$ so active budgets still sum to $1$; unparseable rollouts receive a uniform negative reward.

In Eq.~\eqref{eq:span-adv}, we set stabilizer $\delta = 10^{-4}$; advantages are zeroed whenever group standard deviation is at most $10^{-6}$ or all rollouts are identical. Span gradient budgets in Eq.~\eqref{eq:len-comp} are $\gamma_{\text{line}} = 0.25$, $\gamma_{\text{edge}} = 0.20$, and $\gamma_{\text{struct}} = 0.20$, with transfer budget $\gamma_{\text{trans}} = 0.35$ split into $\gamma_{\text{tr}} = 0.15$ and $\gamma_{\text{hub}} = 0.20$. To prevent gradient spikes on short spans, Eq.~\eqref{eq:len-comp} smooths the denominator to $\max(|\mathcal{S}^{(i)}_k|, 8)$, clips length compensation to $[0.20, 2.0]$, and clips per-token advantages to $[-2, 2]$. On multi-hub and multi-node paths, per-decision sign-gating ensures verified steps never receive negative credit and invalid steps remain non-positive, while an L1 cap keeps $\mathcal{S}^{(i)}_{\text{edge}}$ within $25\%$ of total advantage magnitude.

\subsection{End-to-End Algorithm and Hyperparameters}
\label{app:algo}
Algorithm~\ref{alg:topobound} outlines offline post-training and inference, showing that $\mathcal{G}^*$ is used only during training and never at inference. Table~\ref{tab:hyperparams} lists all core hyperparameters.

\begin{algorithm}[t]
\caption{TopoBound: Post-Training and Test-Time Inference}
\label{alg:topobound}
\footnotesize
\begin{algorithmic}[1]
\Require Frozen base VLM $\pi_0$, dataset $\mathcal{D}_{\text{tr}} = \{(I, q, \mathcal{G}^*)\}$, test query $(I_{\text{te}}, q_{\text{te}})$
\Ensure Post-trained LoRA policy $\pi_\theta$ and test route output $\hat{y}$
\Statex \textbf{Function} \textsc{BuildSubgraph}$(I, q; \pi_0)$: \Comment{Zero external tools, frozen $\pi_0$}
\State \quad Run early-exit prefill of $\pi_0$ on $(I, q)$ up to $0.88L$; compute $\Delta A^{(m)}$ (Eq.~\ref{eq:attn-diff})
\State \quad Aggregate $\Delta A^{(m)}$ to 2D grid, extract entity anchors $\mathcal{P}$, crop $I_{\text{loc}}$
\State \quad Extract Block-4 ViT foreground mask and cluster RGB prototypes $\mathcal{C}$
\State \quad Read target color $c_{\text{sem}}$ on $I_{\text{loc}}$ via $\pi_0$, match $c^*$ (Eq.~\ref{eq:proto-match}), form $\Omega_{\text{tgt}}$ (union if multi-line)
\State \quad Gate visibility $M(p)$ via anchor distance $d(p)$ (Eq.~\ref{eq:topomask}); return $\tilde{I}$
\Statex \textbf{Phase I: Offline Multi-Stage Post-Training} \Comment{Uses training-split $\mathcal{G}^*$ only}
\State Construct $\tilde{I} \leftarrow \textsc{BuildSubgraph}(I, q; \pi_0)$ for $(I, q, \mathcal{G}^*) \in \mathcal{D}_{\text{tr}}$
\State Synthesize structured targets $y$ from $\mathcal{G}^*$; optimize $\mathcal{L}_{\text{SFT}}$ (Eq.~\ref{eq:sft}) $\rightarrow \pi_{\text{SFT}}$
\State Initialize $\pi_\theta \leftarrow \pi_{\text{SFT}}$
\For{step $= 1$ to $T_{\text{RL}}$}
    \State Sample $G = 4$ rollouts $\{y^{(i)}\}_{i=1}^{G} \sim \pi_{\theta_{\text{old}}}(\cdot \mid \tilde{I}, q)$
    \State Partition each $y^{(i)}$ into disjoint spans $\{\mathcal{S}^{(i)}_k\}_{k \in \mathcal{K}}$
    \State Score $\{r^{(i)}_k\}$ against $\mathcal{G}^*$; compute $\hat{A}^{(i)}_k$ (Eq.~\ref{eq:span-adv}) and $\tilde{A}^{(i)}_t$ (Eq.~\ref{eq:len-comp})
    \State Update LoRA $\theta$ by maximizing clipped Topo-GRPO objective $\mathcal{J}(\theta)$ (Eq.~\ref{eq:grpo})
\EndFor
\Statex \textbf{Phase II: Test-Time Inference} \Comment{Zero access to $\mathcal{G}^*$}
\State $\tilde{I}_{\text{te}} \leftarrow \textsc{BuildSubgraph}(I_{\text{te}}, q_{\text{te}}; \pi_0)$ \Comment{Adapters disabled on $\pi_0$}
\State Decode $\hat{y} \sim \pi_\theta(\cdot \mid \tilde{I}_{\text{te}}, q_{\text{te}})$ greedily (no tool loop; Appendix~\ref{app:backbones}); \Return $\hat{y}$
\end{algorithmic}
\end{algorithm}

\begin{table}[t]
\centering
\caption{Core method and post-training hyperparameters of TopoBound.}
\label{tab:hyperparams}
\begingroup
\scriptsize
\setlength{\tabcolsep}{3.0pt}
\sbox0{%
\begin{tabular}{@{}ll@{}}
\toprule
\textbf{Component / Parameter} & \textbf{Setting} \\
\midrule
\multicolumn{2}{@{}l}{\textit{Sparse Visual Subgraph Reconstruction (Zero Trainable Params)}} \\
Probed decoder layers & $33\%\text{--}88\%$ of depth $L$ (early-exit) \\
Foreground hook \& color cue & ViT Block 4; RGB matching ($\lambda = 0.65$) \\
Soft mask visibility & $\alpha_{\text{other}} = 0.36$, $\alpha_{\text{bg}} = 0.35$ \\
Halo transition \& gate radii & $r_{\text{in}}=0.068\,s_{\text{loc}}$, $r_{\text{out}}=0.118\,s_{\text{loc}}$, $0.14\,s_{\text{loc}}$ \\
\midrule
\multicolumn{2}{@{}l}{\textit{Stage-1 Process Supervised Fine-Tuning (LLM-Only LoRA)}} \\
Adapter \& frozen modules & NF4 LoRA ($r{=}16$, $\alpha{=}32$, drop $0.05$); ViT/proj.\ frozen \\
Optimizer \& LR schedule & PagedAdamW-8bit, $1.2\!\times\!10^{-4}$, cosine ($5\%$ warm.) \\
Batch size \& duration & Eff.\ batch $24$, $2$ epochs ($302$ steps), BF16 \\
Input budget \& weight decay & Max length $5120$, $\le 680$k px/view, wd $0.05$ \\
\midrule
\multicolumn{2}{@{}l}{\textit{Stage-2 Topo-GRPO (Span-Decoupled Policy Optimization)}} \\
Adapter \& optimizer & NF4 LoRA ($r{=}16$, $\alpha{=}32$, drop $0.0$), $2.5\!\times\!10^{-5}$ \\
Steps, warmup \& rollout & $T_{\text{RL}}{=}80$, $8\%$ warm., $G{=}4$, temp $0.9$, top-$p$ $0.95$ \\
PPO clip \& KL regularization & $\epsilon{=}0.2$, $\beta{=}8\!\times\!10^{-3}$, max gen.\ $640$ tok \\
Span budgets $(\gamma_{\text{line}},\gamma_{\text{trans}},\gamma_{\text{edge}},\gamma_{\text{struct}})$ & $(0.25,\; 0.35,\; 0.20,\; 0.20)$ \\
Advantage stabilizers & $\delta{=}10^{-4}$, scale $\in [0.2, 2.0]$, $\tilde{A}_t \in [-2, 2]$ \\
\bottomrule
\end{tabular}}%
\usebox0\par\smallskip%
\begin{minipage}{\wd0}\scriptsize\raggedright
$^*$~Applied across all five VLM backbones; see Appendix~\ref{app:backbones} for Qwen3.5-9B's tighter RL trust region ($T_{\text{RL}}{=}40$, $\beta{=}0.04$). proj.: projector; LR: learning rate; warm.: warmup; Eff.: effective; BF16: bfloat16; wd: weight decay; PPO: proximal policy optimization; tok: tokens.
\end{minipage}
\endgroup
\end{table}

\subsection{Prompt Templates}
\label{app:prompts}
Figure~\ref{fig:app_prompts} lists all three concise prompt templates used in TopoBound for TopoMask color readout, structured route generation on ReasonMap, and zero-shot schematic QA on PIDQA, without complex prompt engineering.

\begin{figure}[t]
\centering
\definecolor{promptBg}{HTML}{F7F9FC}
\definecolor{promptRule}{HTML}{B8C5D6}
\fcolorbox{promptRule}{promptBg}{%
\begin{minipage}{\dimexpr\columnwidth-2\fboxsep-2\fboxrule\relax}
\footnotesize\raggedright
\textbf{(1) TopoMask Color Readout ($c_{\text{sem}}$)}\\[-1pt]
\textit{Inputs:} Legend crop, local corridor view $I_{\text{loc}}$.\\
\texttt{Check the map legend (or on-track badges): what exact color represents <line>? Output ONLY one line: COLOR: <color>.}\\[4pt]
\textbf{(2) Structured Route Induction (ReasonMap)}\\[-1pt]
\textit{Inputs:} Reconstructed subgraph $\tilde{I}$, overview, legend.\\
\texttt{Find the optimal metro route from <s1> to <s2> (fewest transfers first, then fewest stops). Write a 3-line topology check (start lines, end lines, transfer decision/hub), then output JSON: \{"start\_lines":[...], "end\_lines":[...], "segments":[\{"line":..., "departure":..., "arrival":..., "via\_stops":[...]\}]\}.}\\[4pt]
\textbf{(3) Zero-Shot Schematic QA (PIDQA)}\\[-1pt]
\textit{Inputs:} Focused high-resolution schematic crop(s) $I_{\text{loc}}$.\\
\texttt{<Original PIDQA question q> Answer concisely with the exact value, count, or normalized tag list.}
\end{minipage}%
}
\caption{Concise prompt templates used across TopoBound.}
\label{fig:app_prompts}
\end{figure}

\section{Experimental Details}
\label{app:exp}

\subsection{Backbone Adaptation and Local Evaluation Protocol}
\label{app:backbones}
\noindent\textbf{Cross-Architecture Adaptation.}
All five backbones use the same frozen-vision, LLM-only NF4 LoRA setup ($r{=}16$, $\alpha{=}32$) with minimal architecture adjustments.
\textbf{Qwen2.5-VL-7B and Qwen3-VL-8B:} native dynamic-resolution encoders and standard decoder attention are used unchanged.
\textbf{Qwen3.5-9B:} its decoder interleaves linear-attention blocks with full-attention layers, so regional focusing probes only full-attention layers within $33\%$--$88\%$ depth. Because recurrent linear layers are more sensitive to RL step sizes, Stage-2 Topo-GRPO uses a tighter trust region with learning rate $5{\times}10^{-6}$, $\beta{=}0.04$, and $40$ steps, aligning native thinking prefixes with Stage-1 SFT.
\textbf{InternVL3.5-8B:} stochastic DropPath in the frozen InternViT encoder is disabled during evaluation so rollout, reference, and policy passes receive identical visual features.
\textbf{Gemma-3-4B:} reconstructed views are resized directly to its fixed $896{\times}896$ SigLIP input without tiling.

\smallskip\noindent\textbf{Unified Local Baseline Evaluation.}
All 10 external open-source baselines and 5 untuned backbones are loaded from official public weights and evaluated via vLLM with greedy decoding at temperature 0. On the concise QA benchmarks ReasonMap-Plus and PIDQA, native thinking prefixes are disabled for thinking-capable models to avoid unfair truncation. On ReasonMap, TopoBound compiles Short and Long answers from the same predicted route graph, keeping route validity identical across both modes. Inference never accesses ground-truth graphs $\mathcal{G}^*$, permitting at most one zero-GT schema-consistency check if an output violates JSON formatting or endpoint consistency. Entries marked $\dagger$ in Table~\ref{tab:main_results} use the same official 11-city split and weighted evaluator~\cite{feng2025reasonmap,feng2026rewardmap}.

\smallskip\noindent\textbf{Motivation Diagnostics.}
In Figure~\ref{fig:motivation}(a), the $79\%$ spillover rate measures the share of full-map excess attention $\Delta A$ falling outside the target line mask on Singapore's downtown North-South Line. In Figure~\ref{fig:motivation}(c), we measure cross-line hijack rates across $789$ intermediate stops on the $80$-query four-city validation split, counting predicted stops that land on non-target crossing lines; raising resolution from $1.0$ to $4.0$ MP lifts the hijack rate by $16.5$ percentage points to $68.5\%$. In Figure~\ref{fig:motivation}(d), the $73\%$ zero-gradient waste rate measures the share of $160$ sampled $G{=}4$ rollout groups across the first $80$ outcome-RL steps on three Qwen backbones that exhibit zero binary outcome variance.

\subsection{Evaluation Metric Formulations}
\label{app:metrics}
Across all $N = 312$ ReasonMap test routes, each sample $n$ carries an additive difficulty weight $u_n = u_{\text{city}}(n) + u_{\text{q}}(n) \in [1.0, 3.0]$, mapping easy, middle, and hard tiers to $0.5$, $1.0$, and $1.5$ for both city and question difficulty. Let $v_n \in \{0, 1\}$ indicate topological validity, requiring matched endpoints, valid line-stop memberships, and consistent transfer stops; let $e_n \in \{0, 1\}$ indicate exact intermediate stop counts across all segments in Long mode. Compared with reference plans, Short mode combines endpoint match $s_{\text{ep}} \in \{0,1\}$ and segment score $s_{\text{seg}}$ into $s_n = \min(10,\, s_{\text{ep}} + s_{\text{seg}}) + 10\,v_n$ up to $20$. Long mode adds intermediate-stop score $s_{\text{via}} \le 10$ to form $s_n = \min(20,\, s_{\text{ep}} + s_{\text{seg}} + s_{\text{via}}) + 20\,v_n$ up to $40$, yielding
\begin{equation}
\begin{aligned}
\text{Wtd Acc} &= \frac{\sum_{n=1}^{N} u_n v_n}{\sum_{n=1}^{N} u_n}, \qquad
\text{Wtd MapScore} = \frac{\sum_{n=1}^{N} u_n s_n}{\sum_{n=1}^{N} u_n}, \\
\text{Strict Acc} &= \frac{1}{N}\sum_{n=1}^{N} v_n e_n, \qquad
\text{HubValid} = \frac{\sum_{n \in \mathcal{N}_{\text{tr}}} h_n}{|\mathcal{N}_{\text{tr}}|},
\end{aligned}
\end{equation}
where $\mathcal{N}_{\text{tr}}$ denotes queries with at least one predicted transfer and $h_n \in \{0, 1\}$ verifies that every predicted junction lies on both adjacent lines in $\mathcal{G}^*$.
Across all $N_{\text{plus}} = 1{,}448$ ReasonMap-Plus queries, Plus Acc follows~\cite{feng2026rewardmap} by weighting exact matches $\mathbb{I}[\hat{a}_n = a_n]$ between predicted answer $\hat{a}_n$ and ground truth $a_n$ with map difficulty $u_{\text{map}}(n) \in \{1.0, 1.5, 2.0\}$:
\begin{equation}
\text{Plus Acc} = \frac{\sum_{n=1}^{N_{\text{plus}}} u_{\text{map}}(n)\,\mathbb{I}[\hat{a}_n = a_n]}{\sum_{n=1}^{N_{\text{plus}}} u_{\text{map}}(n)}.
\end{equation}
Across all $N_{\text{pid}} = 400$ PIDQA queries, overall exact accuracy averages $\mathbb{I}[\hat{a}_n = a_n]$ over all four task types, using normalized tag-set equality for value-based queries. For each $N_c = 100$ counting split with counts $z_n, \hat{z}_n$ and the $N_v = 100$ value split with tag sets $T_n, \hat{T}_n$, we compute
\begin{equation}
\begin{aligned}
\text{MAE} &= \frac{1}{N_c}\sum_{n=1}^{N_c} |\hat{z}_n - z_n|, \qquad
\text{Acc@}{\pm}1 = \frac{1}{N_c}\sum_{n=1}^{N_c} \mathbb{I}\!\big[|\hat{z}_n - z_n| \le 1\big], \\
\text{TagF1} &= \frac{1}{N_v}\sum_{n=1}^{N_v} \frac{2\,|\hat{T}_n \cap T_n|}{|\hat{T}_n| + |T_n|},
\end{aligned}
\end{equation}
scoring $1$ when both predicted and reference sets are empty.

\subsection{Supplementary Ablation and Mechanism Checks}
\label{app:ablation_extra}

\begin{figure*}[t]
\centering
\includegraphics[width=\textwidth]{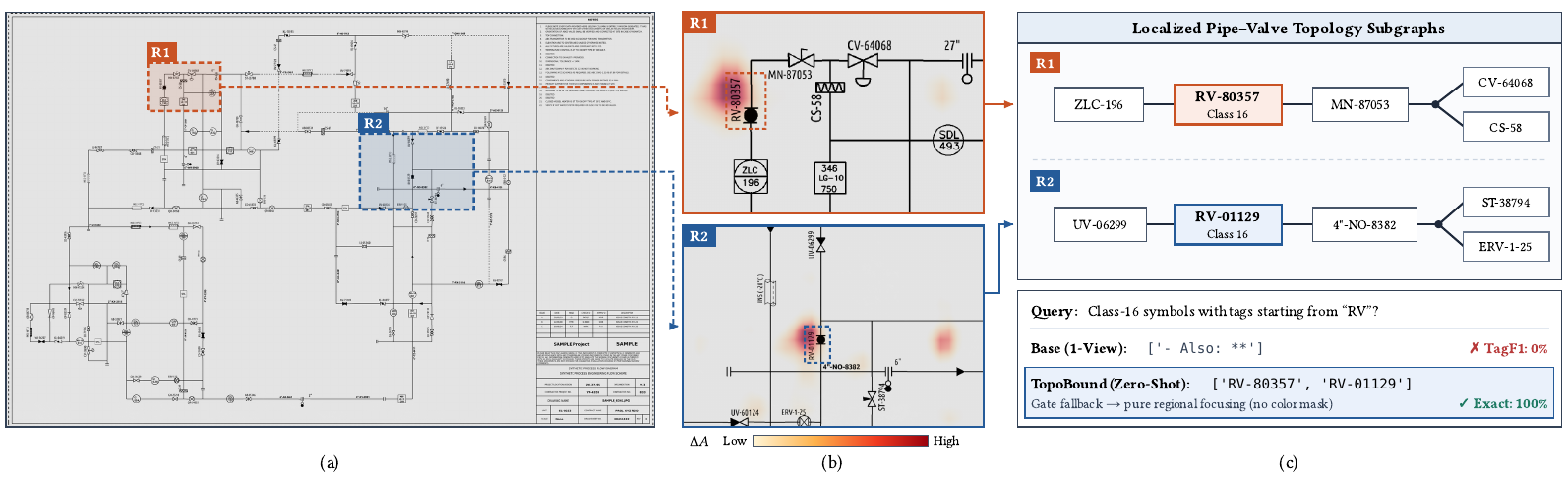}
\caption{Zero-shot cross-modal focusing and topology tracing on monochrome PIDQA Sheet~\#156: (a) full schematic with localized regions R1 and R2, (b) high-resolution crops overlaid with real cross-modal attention maps {\boldmath$\Delta A$} (Eq.~(\ref{eq:attn-diff})), and (c) localized pipe-valve topology subgraphs and zero-shot predictions.}
\label{fig:app_pidqa}
\end{figure*}

\noindent\textbf{Blind-Map Visual Grounding Control.}
Removing map images drops Long accuracy on both the untuned Qwen3-VL-8B base and TopoBound to roughly $10\%$, with near-zero Strict accuracy and zero transfer accuracy. This control confirms visual grounding rather than text priors.

\smallskip\noindent\textbf{Fine-Grained Module Checks.}
On all $312$ ReasonMap routes, subtracting background attention in Eq.~\eqref{eq:attn-diff} lowers mean $L_2$ localization error by $19.2\%$, lifts both-anchors-in-corridor recall by $60\%$ relative, and raises zero-shot strict accuracy with focusing alone by nearly $10\%$ relative. Disabling legend swatch fusion by setting $\lambda{=}0$ in Eq.~\eqref{eq:proto-match} reduces TopoMask activation recall on Singapore's abbreviated lines by over $20$ percentage points. Length compensation in Eq.~\eqref{eq:len-comp} brings a further slight gain on ReasonMap-Plus. Finally, to keep Figure~\ref{fig:ablation_radar} visually comparable across panels, the six axes share outer bounds of $50\%$ for Long Acc, $18$ for Long MapScore, $16\%$ for Strict, $36\%$ for Dense, $24\%$ for Transfer, and $25\%$ for HubValid.

\smallskip\noindent\textbf{$2{\times}2$ Causal Factorial Attention Probe.}
To decouple TopoMask from LoRA post-training in Section~\ref{sec:mechanism}, we test all four combinations across layers 12--31 on the six intersecting Singapore hub lines using Qwen3-VL-8B. Relative to unmasked zoom on the frozen base, applying TopoMask or LoRA alone raises middle-to-deep target purity by over $30\%$ relative on average; combining both lifts mean purity by nearly $60\%$ relative and peaks near $50\%$ at layer~21. Factorial decomposition shows independent positive main effects of $+7.53$ percentage points for TopoMask and $+6.25$ percentage points for LoRA with modest overlap, confirming complementary focusing gains.

\smallskip\noindent\textbf{Stage-1 Supervision Format Control.}
To separate topological process supervision from output formatting, Table~\ref{tab:app_sft_sup} compares plain route text (Plain-Text SFT), direct JSON output without the three-line check (JSON-Only SFT), Process-SFT, and full TopoBound under identical subgraphs and training budget. Switching from plain text to direct JSON improves overall route validity yet lowers transfer accuracy by over two percentage points by skipping explicit line and hub checks. Adding process supervision reverses this drop with a $16.5\%$ relative transfer gain and raises the overall average; adding Stage-2 Topo-GRPO lifts every route planning metric to the top of Table~\ref{tab:app_sft_sup}.

\begin{table}[t]
\centering
\caption{Stage-1 supervision format ablation on Qwen3-VL-8B over identical visual subgraphs.}
\label{tab:app_sft_sup}
\definecolor{tbTint}{HTML}{EAF1FB}
\begingroup
\footnotesize
\setlength{\tabcolsep}{3.30pt}
\renewcommand{\arraystretch}{0.96}
\sbox0{%
\begin{tabular}{@{}lrrrrrr@{}}
\toprule
\textbf{Supervision Variant} & \textbf{Acc $\uparrow$} & \textbf{L-MS $\uparrow$} & \textbf{Dense $\uparrow$} & \textbf{Trans. $\uparrow$} & \textbf{Plus $\uparrow$} & \textbf{Avg $\uparrow$} \\
\midrule
Zero-Shot Subgraph Only & 36.11 & 13.94 & 24.38 & 19.01 & 61.69 & 44.64 \\
Plain-Text SFT & 40.19 & 14.90 & 27.40 & 18.84 & \textbf{86.12} & 55.50 \\
JSON-Only SFT & 42.71 & 15.75 & \underline{30.41} & 16.61 & 85.42 & 56.95 \\
Process-SFT (Stage-1) & \underline{43.75} & \underline{15.77} & \underline{30.41} & \underline{19.35} & 85.65 & \underline{57.72} \\
\rowcolor{tbTint}\textbf{TopoBound (Full)} & \textbf{44.44} & \textbf{16.13} & \textbf{31.51} & \textbf{20.03} & \underline{86.08} & \textbf{58.32} \\
\bottomrule
\end{tabular}}%
\usebox0\par\smallskip%
\begin{minipage}{\wd0}\scriptsize\raggedright
$^*$~Evaluated on the 11 unseen test cities; \textbf{bold}/\underline{underlined}: best/second-best. Acc, Dense, and Trans.: ReasonMap Long Wtd Acc (\%); L-MS: Long MapScore; Plus: ReasonMap-Plus Wtd Acc (\%); Avg: mean of Short, Long, and Plus accuracy (\%).
\end{minipage}
\endgroup
\end{table}

\subsection{Cross-Domain P\&ID Topology}
\label{app:pidqa_vis}
Figure~\ref{fig:app_pidqa} presents a representative zero-shot transfer case on monochrome schematic Sheet~\#156 from PIDQA~\cite{gupta2025pidqa} at $7168{\times}4562$ resolution. Without color cues, TopoMask's consistency gate automatically reverts to pure regional focusing. On the cropped high-resolution regions R1 and R2, excess cross-modal attention $\Delta A$ from Eq.~\eqref{eq:attn-diff} concentrates sharply on the two target Class-16 valves (\texttt{RV-80357} and \texttt{RV-01129}) and their connected pipes. As a result, Qwen3.5-9B + TopoBound recovers both equipment tags with 100\% exact match, whereas the untuned base fails.

\subsection{Sensitivity and System Efficiency}
\label{app:sens_eff}
\begin{table}[t]
\centering
\caption{Three-seed stability and hyperparameter sensitivity on ReasonMap Long.}
\label{tab:app_sens}
\begingroup
\scriptsize
\setlength{\tabcolsep}{5.30pt}
\renewcommand{\arraystretch}{0.96}
\sbox0{%
\begin{tabular}{@{}lrrrrr@{}}
\toprule
\textbf{Setting} & \textbf{Acc $\uparrow$} & \textbf{L-MS $\uparrow$} & \textbf{Strict $\uparrow$} & \textbf{Trans. $\uparrow$} & \textbf{Hub $\uparrow$} \\
\midrule
Qwen3-VL-8B (3-Seed) & 44.33$\pm$0.45 & 16.01$\pm$0.14 & 13.35$\pm$0.19 & 19.69$\pm$0.74 & 21.28$\pm$1.15 \\
Qwen3.5-9B (3-Seed) & 51.30$\pm$1.00 & 18.16$\pm$0.18 & 19.34$\pm$0.37 & 23.69$\pm$2.36 & 29.44$\pm$2.26 \\
\midrule
$\alpha_{\text{other}}{=}0.00$ (Hard) & 44.62 & 16.20 & 14.10 & 19.01 & 21.19 \\
$\alpha_{\text{other}}{=}0.20$ & 45.57 & 16.37 & 11.86 & 20.89 & 23.03 \\
$\alpha_{\text{other}}{=}0.36^\dagger$ & 44.44 & 16.13 & 13.46 & 20.03 & 22.22 \\
$\alpha_{\text{other}}{=}0.60$ & 44.62 & 16.11 & 13.14 & 21.75 & 22.58 \\
$\alpha_{\text{other}}{=}1.00$ (Raw) & 42.62 & 15.76 & 14.10 & 17.12 & 19.21 \\
\midrule
KL $\beta{=}0.000$ & 43.49 & 15.80 & 12.50 & 18.84 & 20.92 \\
KL $\beta{=}0.008^\dagger$ & 44.44 & 16.13 & 13.46 & 20.03 & 22.22 \\
KL $\beta{=}0.050$ & 44.27 & 15.90 & 13.78 & 19.18 & 20.53 \\
\bottomrule
\end{tabular}}%
\usebox0\par\smallskip%
\begin{minipage}{\wd0}\scriptsize\raggedright
$^*$~Top: mean$\pm$std over seeds $\{42, 123, 2026\}$; middle/bottom: sweeps on Qwen3-VL-8B ($\dagger$~marks defaults). Acc, Strict, Trans., and Hub denote Long Wtd Acc, Strict Acc, Transfer Acc, and HubValid (\%); L-MS denotes Long MapScore.
\end{minipage}
\endgroup
\end{table}

\begin{table}[t]
\centering
\caption{Training and end-to-end inference profiles across five backbones.}
\label{tab:app_eff}
\begingroup
\footnotesize
\setlength{\tabcolsep}{4.10pt}
\renewcommand{\arraystretch}{0.96}
\sbox0{%
\begin{tabular}{@{}lrrrrrrrr@{}}
\toprule
\textbf{Backbone} & \textbf{LoRA} & \textbf{Train} & \textbf{VRAM} & \textbf{Loc} & \textbf{Mask} & \textbf{Dec} & \textbf{Tot} & \textbf{Tok} \\
\midrule
Gemma-3-4B & 1.09\% & 12.9h & 7.2G & 23.9s & 1.2s & 17.3s & 42.4s & 396 \\
Qwen2.5-VL-7B & 0.80\% & 8.6h & 13.1G & 20.5s & 3.8s & 45.2s & 69.5s & 325 \\
InternVL3.5-8B & 0.86\% & 12.2h & 11.6G & 27.8s & 2.7s & 35.0s & 65.5s & 366 \\
Qwen3-VL-8B & 0.82\% & 6.6h & 13.7G & 34.4s & 1.7s & 19.6s & 55.7s & 277 \\
Qwen3.5-9B & 0.72\% & 10.4h & 11.3G & 33.4s & 1.8s & 16.3s & 51.5s & 310 \\
\bottomrule
\end{tabular}}%
\usebox0\par\smallskip%
\begin{minipage}{\wd0}\scriptsize\raggedright
$^*$~Measured on 24GB RTX 4090 GPUs. LoRA: tunable parameter share; Train: total GPU-hours; VRAM: peak training memory (GiB). Loc, Mask, Dec, and Tot report per-query wall-clock focusing, CPU TopoMask, decoding, and total latency under 8-way concurrent vLLM serving (amortized throughput is Tot$/8$, i.e., 5.3--8.7\,s/query); Tok: mean generated tokens.
\end{minipage}
\endgroup
\end{table}

Table~\ref{tab:app_sens} reports three-seed stability on Qwen3-VL-8B and Qwen3.5-9B alongside parameter sweeps on Qwen3-VL-8B. Accuracy std stays within $1.0$ percentage point on both backbones. Across $\alpha_{\text{other}} \in [0.20, 0.60]$, soft attenuation consistently beats both hard erasure at $\alpha_{\text{other}}{=}0$ and raw crops at $\alpha_{\text{other}}{=}1$ on transfers and hubs, while KL regularization peaks at $\beta{=}0.008$. Table~\ref{tab:app_eff} reports training and inference costs across all five backbones: LLM-only LoRA tunes roughly $1\%$ of parameters within $13$ GPU-hours and $14$\,GiB VRAM. At inference, per-query wall-clock latency spans $42.4$--$69.5$\,s, or $5.3$--$8.7$\,s/query amortized at 8-way concurrency, with CPU TopoMask taking $1.2$--$3.8$\,s and zero VRAM. The Loc latency of $20.5$--$34.4$\,s reflects hierarchical focusing under vLLM serving; natively fusing early-exit attention probing into the serving engine can further lower localization overhead.

\subsection{End-to-End Case Study}
\label{app:case_study}

\begin{figure*}[t]
\centering
\includegraphics[width=\textwidth]{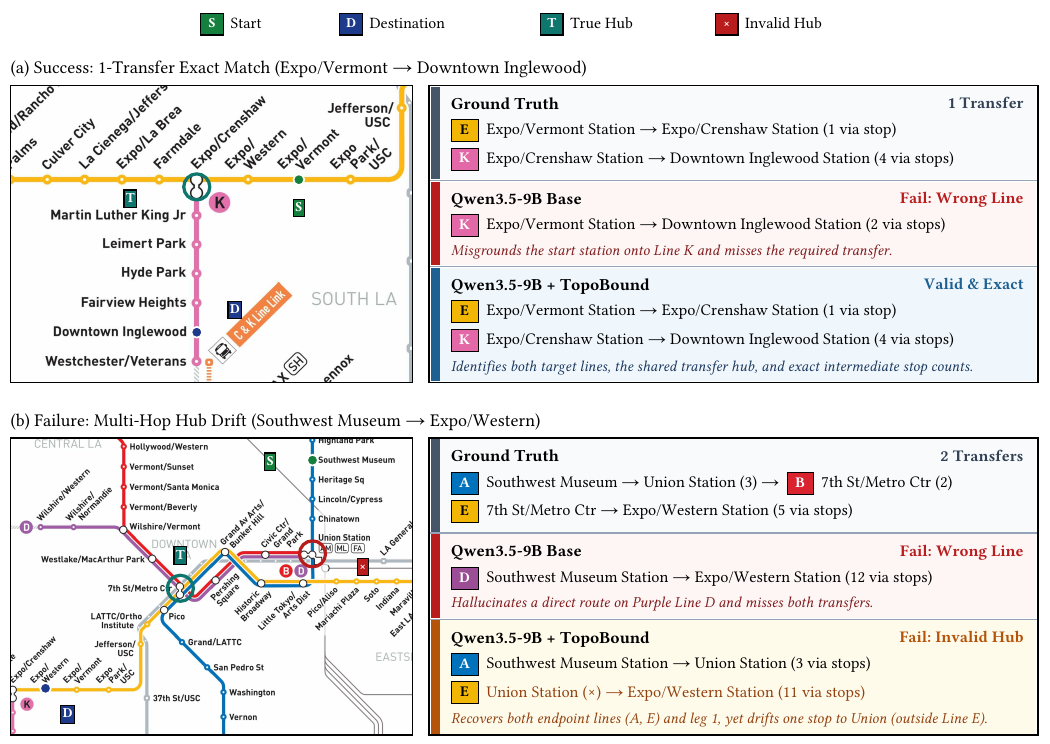}
\caption{End-to-end route predictions on unseen Los Angeles maps (Qwen3.5-9B). (a)~Success case fixing base line error with exact hub and stop counts; (b)~multi-hop failure showing adjacent hub drift at Union Station.}
\label{fig:app_case_study}
\end{figure*}

Figure~\ref{fig:app_case_study} shows two end-to-end routes on unseen Los Angeles maps from Qwen3.5-9B. In Figure~\ref{fig:app_case_study}(a), the untuned base assigns the origin station to Line~K and misses the transfer; TopoBound identifies both target lines, locates the shared Expo/Crenshaw hub, and predicts exact stop counts on both legs. In Figure~\ref{fig:app_case_study}(b), the untuned base fabricates a direct route on Line~D. TopoBound recovers both endpoint lines, triggers a transfer, and counts the first leg accurately, yet shifts the transfer hub by one stop to neighboring Union Station where yellow Line~E does not enter, illustrating the single-pass multi-hop hub bottleneck analyzed in Section~\ref{sec:error_analysis}.

\subsection{Statistical Significance and Per-City Breakdown}
\label{app:sig_city}
\begin{table}[t]
\centering
\caption{Paired McNemar exact tests on ReasonMap Long route validity.}
\label{tab:app_mcnemar}
\begingroup
\footnotesize
\setlength{\tabcolsep}{7.90pt}
\renewcommand{\arraystretch}{0.98}
\sbox0{%
\begin{tabular}{@{}lrrrr@{}}
\toprule
\textbf{Backbone} & \textbf{Base (\%)} & \textbf{Ours (\%)} & \textbf{+Gain / $-$Loss} & \textbf{McNemar $p$} \\
\midrule
InternVL3.5-8B & 8.33 & \textbf{32.69} & +85 / $-$9 & $1.2 \times 10^{-16}$ \\
Qwen2.5-VL-7B & 9.29 & \textbf{41.67} & +104 / $-$3 & $2.5 \times 10^{-27}$ \\
Qwen3-VL-8B & 27.24 & \textbf{50.32} & +85 / $-$13 & $4.0 \times 10^{-14}$ \\
Qwen3.5-9B & 23.08 & \textbf{59.29} & +115 / $-$2 & $8.3 \times 10^{-32}$ \\
\bottomrule
\end{tabular}}%
\usebox0\par\smallskip%
\begin{minipage}{\wd0}\scriptsize\raggedright
$^*$~Unweighted route validity across all $N{=}312$ test queries on the four dynamic-resolution backbones. +Gain / $-$Loss counts queries flipped from invalid to valid vs.\ valid to invalid; McNemar $p$ reports two-sided exact $p$-values.
\end{minipage}
\endgroup
\end{table}

\begin{table}[t]
\centering
\caption{Per-city unseen generalization on ReasonMap Long.}
\label{tab:app_percity}
\definecolor{tbTint}{HTML}{EAF1FB}
\begingroup
\footnotesize
\setlength{\tabcolsep}{9.05pt}
\renewcommand{\arraystretch}{0.96}
\sbox0{%
\begin{tabular}{@{}llrrrrr@{}}
\toprule
\textbf{City} & \textbf{Diff.} & \textbf{$N$} & \textbf{Base} & \textbf{Ours} & \textbf{$\Delta$} & \textbf{Exact} \\
\midrule
Beijing & Hard & 40 & 6.49 & \textbf{30.81} & +24.32 & 5.00 \\
Hangzhou & Hard & 39 & 13.33 & \textbf{41.11} & +27.78 & 7.69 \\
Los Angeles & Hard & 34 & 0.00 & \textbf{61.59} & +61.59 & 23.53 \\
Singapore & Hard & 39 & 8.94 & \textbf{48.60} & +39.66 & 23.08 \\
\midrule
Budapest & Middle & 17 & 5.17 & \textbf{53.45} & +48.28 & 35.29 \\
Geneva & Middle & 18 & 26.32 & \textbf{82.46} & +56.14 & 22.22 \\
Lisboa & Middle & 35 & 35.00 & \textbf{59.17} & +24.17 & 11.43 \\
\midrule
Auckland & Easy & 32 & 35.90 & \textbf{64.10} & +28.21 & 21.88 \\
Miami & Easy & 7 & 73.33 & \textbf{100.00} & +26.67 & 57.14 \\
Rome & Easy & 40 & 32.38 & \textbf{54.29} & +21.90 & 25.00 \\
Toronto & Easy & 11 & 33.33 & \textbf{91.67} & +58.33 & 36.36 \\
\bottomrule
\end{tabular}}%
\usebox0\par\smallskip%
\begin{minipage}{\wd0}\scriptsize\raggedright
$^*$~Evaluated on Qwen3.5-9B in \%. Diff.: official city difficulty tier; $N$: test routes per city; Base/Ours: difficulty-weighted accuracy (Wtd Acc); $\Delta$: absolute gain; Exact: strict exact match (Strict Acc).
\end{minipage}
\endgroup
\end{table}

Table~\ref{tab:app_mcnemar} confirms significant route-validity gains over untuned bases across all four dynamic-resolution backbones under paired McNemar tests ($p < 10^{-13}$). On Qwen3.5-9B, $95\%$ bootstrap intervals stay well above baseline under item-level $[46.74, 58.39]$ and city-clustered $[44.01, 62.61]$ resampling; fixed-resolution Gemma-3-4B also nearly doubles ReasonMap-Plus accuracy. Table~\ref{tab:app_percity} shows double-digit gains averaging $+37.91$ points across all 11 unseen cities, confirming broad cross-city generalization.

\subsection{Cross-Backbone RL Verification and Zero-Shot Plug-in}
\label{app:cross_rl}
\begin{table}[t]
\centering
\caption{Cross-backbone comparison of composite scalar GRPO and Topo-GRPO on ReasonMap Long.}
\label{tab:app_cross_rl}
\definecolor{tbTint}{HTML}{EAF1FB}
\begingroup
\footnotesize
\setlength{\tabcolsep}{5.20pt}
\renewcommand{\arraystretch}{0.96}
\setlength{\aboverulesep}{0.22ex}
\setlength{\belowrulesep}{0.22ex}
\sbox0{%
\begin{tabular}{@{}llcccc@{}}
\toprule
\textbf{Backbone} & \textbf{RL Variant} & \textbf{Acc$\uparrow$} & \textbf{L-MS$\uparrow$} & \textbf{Exact$\uparrow$} & \textbf{FakeVia$\downarrow$} \\
\midrule
Qwen3-VL-8B & Comp.\ Scalar GRPO & \textbf{44.79} & 16.12 & 12.82 & 8.88 \\
\rowcolor{tbTint} Qwen3-VL-8B & Topo-GRPO & 44.44 & \textbf{16.13} & \textbf{13.46} & \textbf{8.23} \\
\midrule
Qwen2.5-VL-7B & Comp.\ Scalar GRPO & \textbf{36.37} & \textbf{13.94} & 9.62 & 22.42 \\
\rowcolor{tbTint} Qwen2.5-VL-7B & Topo-GRPO & 35.59 & 13.74 & \textbf{10.58} & \textbf{18.03} \\
\bottomrule
\end{tabular}}%
\usebox0\par\smallskip%
\begin{minipage}{\wd0}\scriptsize\raggedright
$^*$~\textbf{Bold}: better per backbone. Comp.\ Scalar GRPO sums identical graph rewards into one scalar. Acc: Long Wtd Acc (\%); L-MS: Long MapScore; Exact: Strict Acc (\%); FakeVia: fabricated intermediate stop rate (\%).
\end{minipage}
\endgroup
\end{table}

Table~\ref{tab:app_cross_rl} compares composite scalar GRPO, which sums identical graph rewards into one scalar unlike binary 0/1 GRPO in Table~\ref{tab:ablation}, against Topo-GRPO on Qwen3-VL-8B and Qwen2.5-VL-7B. Across $312$ routes, one hard route shifts weighted accuracy by ${\sim}0.5\%$, keeping slight single-run gaps within Table~\ref{tab:app_sens}'s seed variance. Instead, Topo-GRPO consistently improves fine-grained quality, lifting strict accuracy by $0.80$ points, cutting fabricated stops by $13.5\%$ relative on average and $19.6\%$ on Qwen2.5-VL-7B, and beating scalar GRPO on PIDQA in Table~\ref{tab:pidqa}. In zero-shot plug-in checks, subgraph reconstruction alone lifts Qwen3-VL-8B by ${\sim}70\%$ relative on Long accuracy and MapScore while 3D-tuned SpatialReasoner-7B gains under $4\%$, confirming synergy with topological post-training.

\end{document}